\newif\iftechreport
\techreporttrue

\iftechreport
\PassOptionsToPackage{capitalize}{cleveref}
\documentclass[10pt,letterpaper]{arxivpreprint}

\usepackage{newtxtt,amsmath,amssymb,mathtools,wrapstuff,titletoc}
\makeatletter
\definecolor{worvred}{HTML}{CC3322}\definecolor{worvpanel}{HTML}{F8F7F6}
\colorlet{accent}{worvred}
\hypersetup{urlcolor=worvred,linkcolor=worvred,citecolor=worvred,pdftitle={WoRV-0: Native Robot Control with Memory and Reasoning from Simulated Demonstrations}}
\pdfmapline{+worvb <worvb.ttf <T1-WGL4.enc}
\DeclareFontFamily{T1}{worv}{}
\DeclareFontShape{T1}{worv}{b}{n}{<-> s * [0.92] worvb}{}
\DeclareFontShape{T1}{worv}{m}{n}{<-> ssub * worv/b/n}{}
\DeclareFontShape{T1}{worv}{bx}{n}{<-> ssub * worv/b/n}{}
\newcommand{\worvfont}{\fontfamily{worv}\bfseries}
\titleformat*{\section}{\Large\worvfont\color{worvred}}
\AtEndPreamble{
  \definecolor{oursrow}{HTML}{FBE8E4}%
  \setlist[itemize]{noitemsep,leftmargin=*,topsep=0em}}

\newif\ificmlshowauthors\icmlshowauthorstrue
\newcommand{\icmltitlerunning}[1]{}
\newcommand{\icmlcorrespondingauthor}[2]{}
\newcommand{\printAffiliationsAndNotice}[1]{}
\renewcommand{\onecolumn}{}
\RenewDocumentCommand{\twocolumn}{+O{}}{{\setlength{\parindent}{0pt}\setlength{\parskip}{0pt}#1\par}}

\newlength{\tr@w}
\newcommand{\icmltitle}[1]{%
  \enlargethispage{0.45cm}%
  \hbox to \linewidth{\includegraphics[height=0.55cm]{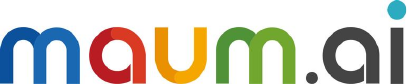}\hfill
    \raisebox{-0.075cm}{\includegraphics[height=0.62cm]{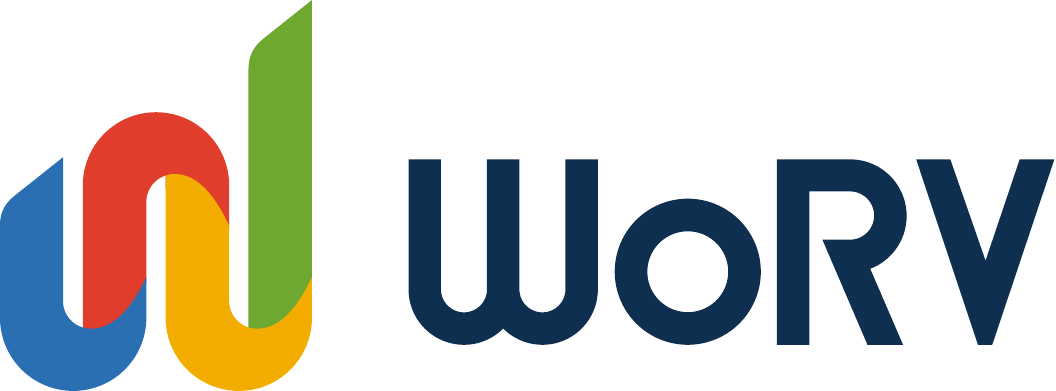}}}\vskip 0.55cm minus 0.25cm
  \settowidth{\tr@w}{\huge\worvfont\begin{tabular}{@{}c@{}}#1\end{tabular}}%
  \edef\tr@s{\fpeval{round(20.74*0.997*\linewidth/\tr@w,2)}}%
  {\centering\nohyphens{\fontsize{\tr@s}{\fpeval{1.06*\tr@s}}\worvfont #1\par}}\vskip 0.42cm minus 0.17cm}

\newcount\tr@n
\newcommand{\icmlsetsymbol}[2]{\global\@namedef{tr@sym@#1}{#2}}
\newenvironment{icmlauthorlist}{\begingroup\let\small\normalsize\setstretch{1.12}\centering}{\par\endgroup\vskip 0.3cm minus 0.15cm}
\newcommand{\tr@number}[1]{\ifcsname tr@aff@#1\endcsname\else\global\advance\tr@n 1 \expandafter\xdef\csname tr@aff@#1\endcsname{\the\tr@n}\fi}
\newcommand{\icmlauthor}[2]{\begingroup\def\tr@num{}\def\tr@sym{}%
  \@for\tr@k:=#2\do{\ifcsname tr@sym@\tr@k\endcsname
      \eappto\tr@sym{\noexpand\mkern1mu\expandafter\noexpand\csname tr@sym@\tr@k\endcsname}%
    \else\tr@number{\tr@k}\edef\tr@num{\ifx\tr@num\@empty\else\tr@num,\fi\csname tr@aff@\tr@k\endcsname}\fi}%
  \sffamily\bfseries\mbox{#1$^{\tr@num\tr@sym}$}\endgroup}
\newcommand{\tr@affs}{}
\newcommand{\icmlaffiliation}[2]{\tr@number{#1}%
  \xappto\tr@affs{\ifx\tr@affs\@empty\else, \fi\noexpand\affiliationformat[\csname tr@aff@#1\endcsname]{\unexpanded{#2}}}}
\newcommand{\icmlkeywords}[1]{{\centering\tr@affs\par\vskip 0.12cm
  \small$^{\coremark}$Core contributor, $^{\dagger}$Corresponding author, \hyperlink{credits}{Contributions}\par}\vskip 0.3cm minus 0.2cm}

\renewenvironment{abstract}{\par\vskip 0.2cm minus 0.15cm\setlength{\parindent}{0pt}\setlength{\parskip}{0pt}%
  \tcolorbox[enhanced,colback=worvpanel,frame hidden,arc=7.29pt,sharp corners=north,boxrule=0pt,left=6mm,right=6mm,top=2.2mm,bottom=2.6mm,before skip=0pt,after skip=0pt]%
  {\centering\large\worvfont\color{worvred}Abstract\par}\vskip 0.1cm\small}
  {\endtcolorbox\clearpage\contentslist\clearpage}

\titlecontents{section}[1.6em]{\addvspace{12pt}\normalsize\worvfont\color{worvred}\def\@linkcolor{worvred}}{\contentslabel{1.6em}}{\hspace*{-1.6em}}{\hfill\contentspage}[\vspace{4pt}]
\newcommand{\contentsentry}[1]{\titlecontents{#1}[4.2em]{\normalsize\sffamily\mdseries\color{black}\def\@linkcolor{black}}{\contentslabel{2.6em}}{}{\enspace\titlerule*[0.75em]{.}\makebox[1.7em][r]{\contentspage}}[\vspace{4pt}]}
\contentsentry{subsection}
\newcommand{\contentslist}{\begingroup\hypersetup{linkcolor=black}\setlength{\parskip}{0pt}{\noindent\LARGE\worvfont\color{worvred}Contents\par}\vskip 0.45cm\@starttoc{toc}\endgroup}
\apptocmd{\appendix}{\phantomsection\addcontentsline{toc}{section}{Appendix}\addtocontents{toc}{\protect\setcounter{tocdepth}{1}}\contentsentry{section}}{}{}

\AtBeginDocument{\NewCommandCopy\tr@cref\cref
  \RenewDocumentCommand{\cref}{s m}{\IfBooleanTF{#1}{\tr@cref*{#2}}{\tr@cref{#2}\def\tr@label{#2}\def\tr@letters{}\futurelet\tr@next\tr@panel}}}
\def\tr@panel{\ifcat\noexpand\tr@next a\let\tr@do\tr@add
  \else\ifx\tr@next-\ifx\tr@letters\@empty\let\tr@do\relax\else\let\tr@do\tr@add\fi
  \else\let\tr@do\tr@link\fi\fi\tr@do}
\def\tr@add#1{\appto\tr@letters{#1}\futurelet\tr@next\tr@panel}
\def\tr@link{\ifx\tr@letters\@empty\else\hyperref[\tr@label]{\tr@letters}\fi}

\AtEndPreamble{\setlength{\bibsep}{2.5pt plus 0.5pt}}
\newenvironment{sidetable}[1][]{\wrapstuff[r,type=table,width=0.49\linewidth,hsep=1.4em]}{\endwrapstuff}
\makeatother

\else
\documentclass{article}

\usepackage{microtype}
\usepackage{graphicx}
\usepackage{subcaption}
\usepackage{booktabs}
\usepackage{hyperref}

\usepackage[preprint]{icml2027}    

\usepackage{amsmath}
\usepackage{amssymb}
\usepackage{mathtools}
\usepackage{amsthm}
\usepackage[capitalize,noabbrev]{cleveref}
\newenvironment{sidetable}[1][!t]{\begin{table}[#1]}{\end{table}} 
\fi

\usepackage{xcolor}
\usepackage{colortbl}
\usepackage{array}
\usepackage{multirow}
\usepackage{pifont}
\usepackage{xspace}
\usepackage[normalem]{ulem}

\newif\ifdraftnotes
\draftnotesfalse

\ifdraftnotes
  \newcommand{\TODO}[1]{\textbf{\textcolor{red}{[TODO: #1]}}}
  
  \newcommand{\note}[2]{\textcolor{blue}{[\textbf{#1}: #2]}}
  \newcommand{\del}[1]{\textcolor{red}{\sout{#1}}}
\else
  \newcommand{\TODO}[1]{}
  
  \newcommand{\note}[2]{}
  \newcommand{\del}[1]{}
\fi

\newcommand{\method}{WoRV-0\xspace}
\newcommand{\methodbase}{WoRV-0-Base\xspace}

\newcommand{\ak}{Adaptive Keypose\xspace}

\usepackage{tabularx}
\usepackage{xltabular} 
\newcolumntype{L}{>{\raggedright\arraybackslash}X}
\definecolor{oursrow}{HTML}{E3F0F1}
\newcommand{\ours}{\rowcolor{oursrow}}
\newcommand{\tablestyle}[1][5pt]{\small\setlength{\tabcolsep}{#1}\renewcommand{\arraystretch}{1.12}}

\newcommand{\cmark}{\ding{51}}

\newcommand{\na}{\textcolor{black!35}{--}}
\newcommand{\apireference}[1]{%
  \specialrule{0.8pt}{3pt}{4pt}
  \multicolumn{#1}{l}{\footnotesize\itshape General-purpose API models (for reference only)}\\}
\newcommand{\refscore}[1]{\textcolor{black!65}{#1}}
\newcommand{\modelgroup}[2]{\multicolumn{#1}{l}{\footnotesize\itshape\color{black!75}#2}\\}
\newcommand{\best}[1]{\textbf{#1}}

\usepackage{enumitem}
\setlist{leftmargin=1.4em, itemsep=3pt, topsep=4pt, parsep=0pt}

\newcommand{\paragrapht}[1]{\noindent\textbf{#1}}

\ifdraftnotes
  
  \newcommand{\citetodo}[1]{\textcolor{red}{[#1]}}
\else
  
  \newcommand{\citetodo}[1]{}
\fi

\usepackage{fancyvrb}
\usepackage{float}
\usepackage{placeins}
\usepackage{tcolorbox}
\tcbuselibrary{skins}
\newtcolorbox{samplebox}[1][]{enhanced, colback=black!2, colframe=black!35, boxrule=0.4pt, arc=1pt,
  left=3pt, right=3pt, top=2pt, bottom=2pt, fontupper=\fontsize{6.3pt}{7.6pt}\selectfont\ttfamily, #1}
\newcommand{\role}[1]{\textcolor{black!55}{\textbf{\textsf{#1}}}}
\newcommand{\hl}[1]{\textcolor{red!70!black}{#1}}

\ifdefined\ispreprint
  \renewcommand{\toptitlebar}{\hrule height1pt\vskip .14in}
  \renewcommand{\bottomtitlebar}{\vskip .14in\hrule height1pt\vskip .11in}
\fi
\newcommand{\coremark}{\textcolor[HTML]{E03D2C}{\ensuremath{\blacklozenge}}}
\ificmlshowauthors
  \makeatletter
  \def\icmlcorrespondingauthor@text{Seungryong Kim, Youngjae Yu, Sunghwan Hong and Yunsung Lee}
  \makeatother
\fi

\icmltitlerunning{WoRV-0: Native Robot Control with Memory and Reasoning}

\hypersetup{pdfsubject={WoRV-0 Technical Report}}
\begin{document}

\twocolumn[
  \icmltitle{WoRV-0: Native Robot Control with Memory and Reasoning\texorpdfstring{\\}{ }from Simulated Demonstrations}

  \ificmlshowauthors
\icmlsetsymbol{core}{\coremark}
\icmlsetsymbol{cor}{\dag}
\makeatletter\iftechreport\tr@number{maum}\fi\makeatother 
\begin{icmlauthorlist}
  \small
  \icmlauthor{Suhwan Choi}{core,snu}\quad
  \icmlauthor{Jaeyoon Jung}{core,maum}\quad
  \icmlauthor{Seonghu Jeon}{core,maum,kaist}\quad
  \icmlauthor{Woojin Cheong}{core,maum,snu}\quad
  \icmlauthor{MinSeo Kim}{core,maum,snu}\\[2pt]
  \icmlauthor{Tongmin Kim}{maum,kaist}\quad
  \icmlauthor{Jin Hyeon Kim}{maum,kaist}\quad
  \icmlauthor{Junsu Kim}{maum,kaist}\quad
  \icmlauthor{Kyochul Jang}{snu}\quad
  \icmlauthor{Junhyeok Choi}{maum,snu}\quad
  \icmlauthor{Hyunkoo Lee}{maum,kaist}\\[2pt]
  \icmlauthor{Seungryong Kim}{cor,kaist}\quad
  \icmlauthor{Youngjae Yu}{cor,snu}\quad
  \icmlauthor{Sunghwan Hong}{core,cor,eth}\quad
  \icmlauthor{Yunsung Lee}{core,cor,maum}
\end{icmlauthorlist}
\icmlaffiliation{maum}{MAUM.AI}
\icmlaffiliation{snu}{Seoul National University}
\icmlaffiliation{kaist}{KAIST}
\icmlaffiliation{eth}{ETH Zurich}
\else
    \begin{icmlauthorlist}\icmlauthor{Anonymous Authors}{anon}\end{icmlauthorlist}
    \icmlaffiliation{anon}{Anonymous Institution}
    \icmlcorrespondingauthor{Anonymous Author}{anon.email@domain.com}
  \fi

  \icmlkeywords{Native Robot Control, Memory, Robot Learning, Embodied Reasoning, Vision-Language Models}

  \vskip 0.06in
  {\centering
    \includegraphics[width=0.98\textwidth]{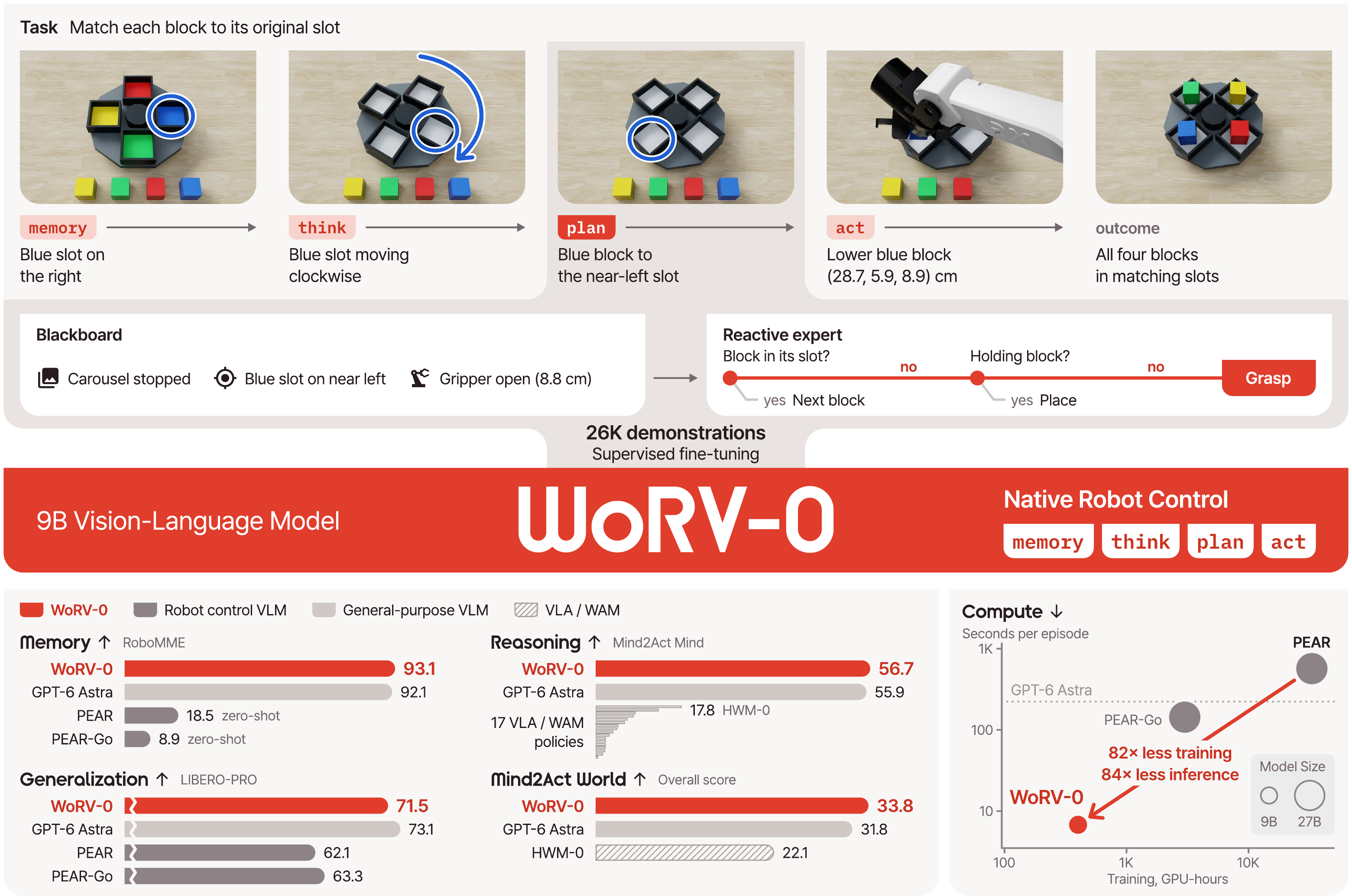}\par
    \captionof{figure}{\textbf{WoRV-0.} A training demonstration (top), the model (middle) and results with compute cost (bottom).}
    \label{fig:overview}
  \par}
  \vskip 0.06in
]

\printAffiliationsAndNotice{\textsuperscript{\coremark}Core contributor. \textsuperscript{\dag}Corresponding author. \hyperlink{credits}{Contributions}. }

\raggedbottom

\begin{abstract}
Frontier vision-language models (VLMs) can control robots through their native text interface even on tasks that require memory and reasoning.
On RoboMME, zero-shot success reaches 92.1\% for GPT-6 Astra but only 2.6--18.5\% for the three open-weight robot control VLMs we evaluate.
We introduce \method, a compact 9B VLM trained in simulation to remember, reason and act.
It remembers evidence that is no longer visible, infers rules from the outcomes of its actions and controls the robot through \ak, a text-based action representation that specifies how to move and when to request feedback.
Our data engine provides supervision for all three abilities by recording what an expert observes, remembers and decides throughout each demonstration.
After just 401 H200 GPU-hours of supervised robot training on 26K simulated demonstrations, a single checkpoint achieves 93.1\% success on RoboMME, scores 33.8 on the Mind2Act World Clean validation split and reaches 71.5\% success on LIBERO-PRO.
\method uses about $1/82$ of the robot training GPU-hours and $1/84$ of the model time per LIBERO-PRO episode reported for PEAR.
Our model weights, code, and data are available at \url{https://worv-ai.github.io/worv-0/}
\end{abstract}

\begin{figure*}[t]
  \centering
  \includegraphics[width=\textwidth]{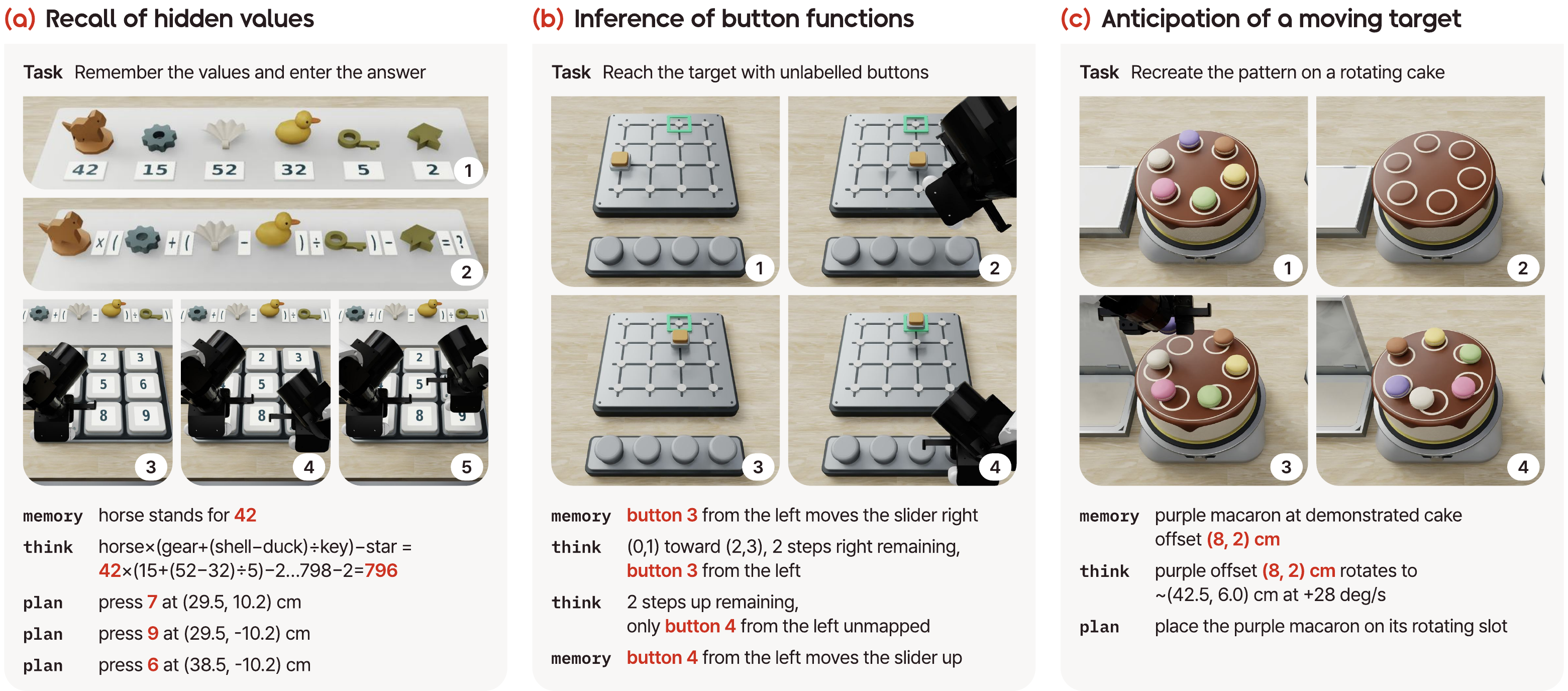}
  \caption{\textbf{\method in Mind2Act World.} The model recalls symbol values to compute a keypad code (a), learns a control rule by probing buttons (b) and predicts where to place a macaron as the cake rotates (c).}
  \label{fig:rollouts}
\end{figure*}

\section{Introduction}
\label{sec:intro}

Frontier vision-language models (VLMs) can control robots through their native text interface~\citep{jedlicki2026frontier}. Given a task instruction and camera observations, the language decoder directly generates executable motion commands as text. The robot executes these commands and returns new observations. This form of \emph{native robot control} allows the model to draw on earlier observations and revise its decisions as the task unfolds.

Smaller, open-weight VLMs trained for native robot control (\emph{robot control VLMs}) manipulate objects in unfamiliar scenes and operate physical robots~\citep{tang2026pear,hu2026roma,chen2026peargo}. On RoboMME~\citep{dai2026robomme}, however, GPT-6 Astra solves 92.1\% of episodes zero-shot~\citep{jedlicki2026frontier}, compared with 2.6--18.5\% for PEAR, PEAR-Go and SPAR~\citep{tang2026pear,chen2026peargo,zhang2026spar} in our zero-shot evaluation (\cref{tab:robomme}).

One difficulty is that the same scene can call for different actions depending on what happened earlier. A robot counting completed placements must distinguish successful transfers from missed grasps. Some tasks also require active exploration. In Mind2Act World~\citep{huang2026mind2act}, a robot tests how four unlabelled buttons move a slider (\cref{fig:rollouts}b). The slider resets and a target appears. The robot can see the target, but only its earlier experiments tell it which button to press.

Even physically simple tasks can demand substantial reasoning. The Mind suite of Mind2Act World tests whether robots can infer and apply rules while keeping the physical demands low. On the Clean test split, HWM-0~\citep{wang2026hwm} leads 17 end-to-end policies with 17.8 out of 100. GPT-6 Astra scores 55.9 in the separate agent track (\cref{tab:mind2act_full}). These results suggest that learning to manipulate objects does not necessarily teach a model to remember past observations or reason from the consequences of its actions. Frontier VLMs demonstrate that these capabilities can coexist in a single model.

\textbf{\emph{How can we teach a compact VLM to remember, reason and act during manipulation?}}

\begin{figure*}[t]
  \centering
  \includegraphics[width=\textwidth]{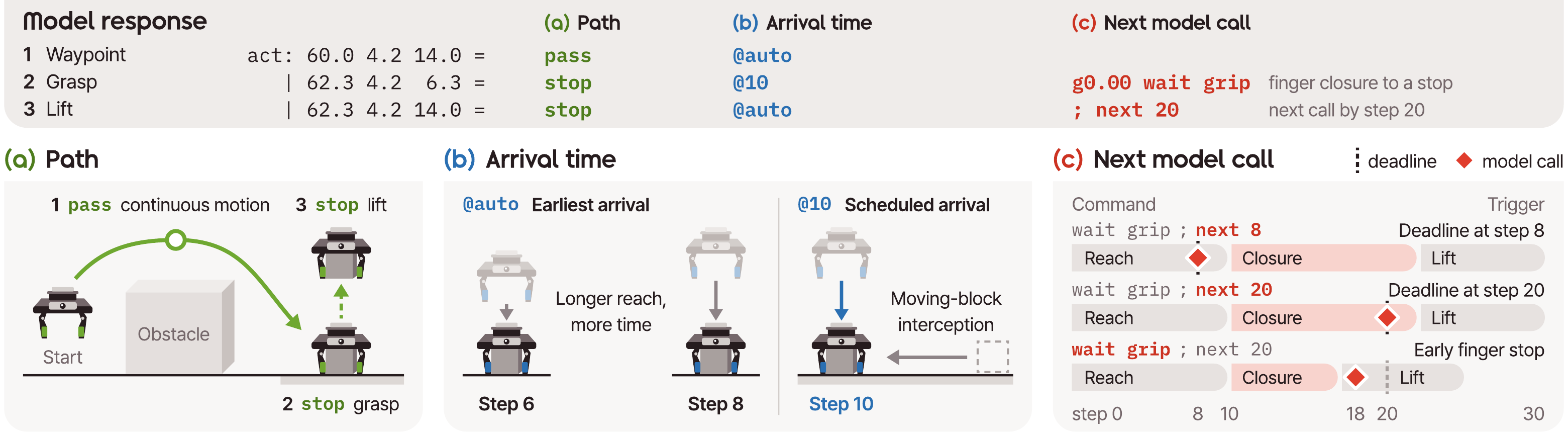}
  \caption{\textbf{Adaptive Keypose.} The model specifies the path (a), arrival times (b) and the next observation deadline (c). A completed wait can trigger an earlier call.}
  \label{fig:ak}
\end{figure*}

We introduce \method, a 9B VLM that learns to remember, reason and act from simulated experience. Our demonstrations explicitly record what the robot discovers, when it discovers it and how that knowledge guides its actions. To generate this supervision, we run reactive experts in simulation. At each decision, our data engine records the expert's memory updates, reasoning and actions using only the evidence available up to that point. We train \method to generate all three in a single text response. Predicting one gripper pose at a time requires a model call at every waypoint. We introduce \ak, a text format that pairs a sequence of timed gripper poses with a deadline for the next observation (\cref{fig:ak}). The model can thus plan a grasp and a lift in one response, then check whether the grasp holds before continuing the lift.

We first train \methodbase on visual reasoning about objects, space and motion. We then jointly train \method on 26K simulated demonstrations from LIBERO, RoboMME and Mind2Act World, interleaved with visual reasoning examples. A single supervised training run produces one checkpoint for all three domains without online reinforcement learning.

\paragrapht{Contributions.}
\begin{enumerate}
  \item \textbf{Native robot control with memory and reasoning.}
  A single 9B checkpoint solves 93.1\% of RoboMME test episodes and scores 33.8 on the Mind2Act World Clean validation split, with 56.7 on Mind. It reaches 71.5\% on LIBERO-PRO, ahead of PEAR and PEAR-Go by 9.4 and 8.2 points.
  \item \textbf{Learning from simulated experience.}
  Our data engine generates 26K demonstrations across 84 tasks, recording how reactive experts revise their plans as new evidence emerges. We introduce \ak to express motion paths, arrival times and the next observation deadline alongside the model's reasoning.
  \item \textbf{Training and inference efficiency.}
  We vary batch size to balance supervision across updates and distribute long sequences across GPUs. Joint robot training takes 401 H200 GPU-hours, and inference averages 6.78 seconds of model time per LIBERO-PRO episode. The corresponding figures reported for PEAR are $82\times$ and $84\times$ as high, respectively~\citep{chen2026peargo,hu2026roma}.
\end{enumerate}

\begin{figure*}[t]
  \centering
  \includegraphics[width=\textwidth]{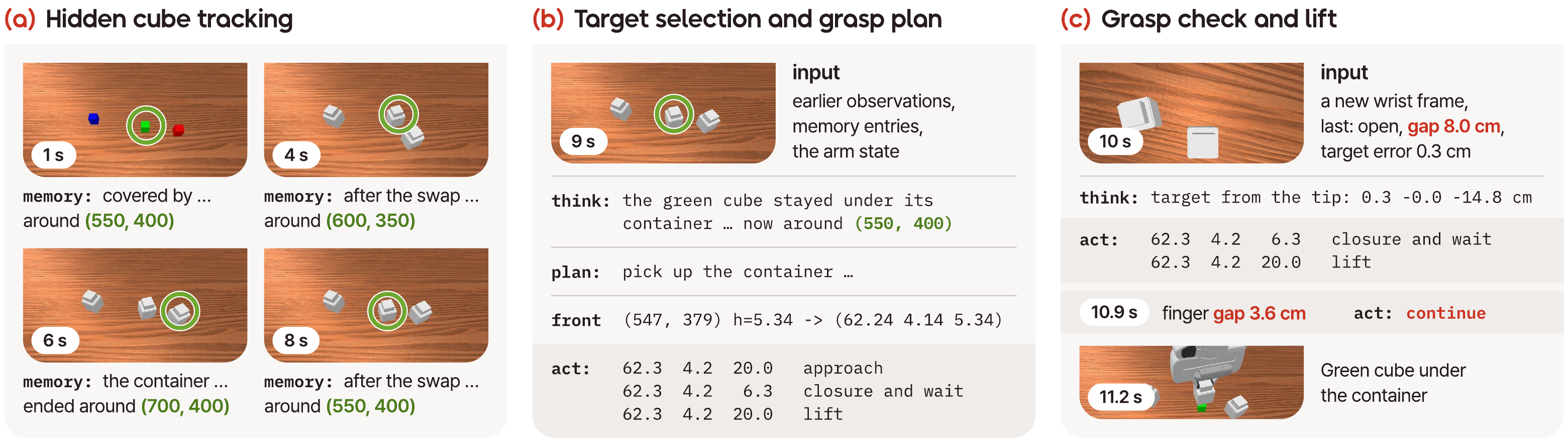}
  \caption{\textbf{From memory to motion.} In this RoboMME training example, the expert tracks the cover hiding a cube (a), uses its last recorded position to select a grasp (b) and checks the finger gap before continuing the lift (c).}
  \label{fig:sample}
\end{figure*}

\section{Related Work}
\label{sec:related}

\paragrapht{Native robot control.}
OpenVLA uses discrete action tokens~\citep{kim2025openvla}. Robot control VLMs write commands as text. PEAR transfers to physical robots~\citep{tang2026pear}, PEAR-Go~\citep{chen2026peargo} improves transfer to RoboLab~\citep{yang2026robolab} and RoMA transfers to LIBERO-PRO without LIBERO training~\citep{hu2026roma}. TurboRUA combines demonstrations with RL~\citep{zhang2026turborua}. Concurrent work SPAR trains a 9B model across multiple embodiments~\citep{zhang2026spar}.

\paragrapht{Memory and reasoning in robot control.}
LTM-$\pi$ encodes visual transitions~\citep{sun2026ltm}, while GPS-VLA combines perceptual and symbolic memory~\citep{manas2026gpsvla}. \mbox{PonderPounce}~\citep{choi2026ponderpounce} keeps the episode history in a pretrained multimodal language model. A separate controller acts on its latest representation. SimpleMemVLA~\citep{yin2026simplememvla} conditions a flow-matching action head on timestamped video features. RoboMME compares symbolic, perceptual, and recurrent memory under a shared policy backbone and finds that their relative strengths vary by task~\citep{dai2026robomme}. In \method, a single decoder can consult both earlier images and its own written record of events when generating motion commands.

\paragrapht{Learning from simulation.}
MimicGen adapts human motions to new scenes~\citep{mandlekar2023mimicgen}. Guava distils frontier interactions and recovery attempts~\citep{liu2026guava}. Agentic Data Curation uses policy failures to improve the expert and its demonstrations~\citep{zhu2026agentic,kim2026cook}. Datum uses simulator state to script reasoning and actions for LIBERO~\citep{zhang2026datum}. Our expert also records how the evidence for an action accumulates over time, including observations made while the robot waits.

\section{\method}
\label{sec:worv0}

Native robot control requires the model to retain information across observations, revise its plans in response to feedback and decide when to observe the scene again. \method formulates robot control as a multi-turn conversation, with explicit reasoning and memory to support decisions across turns. We introduce \ak, a text-based action representation that specifies both how the robot moves and when the model receives new observations.

\subsection{Robot Control as a Multi-Turn Conversation}
\label{sec:worv0:format}

At each turn, the Qwen3.5-9B~\citep{qwen2026qwen35} decoder uses the conversation so far to reason and issue commands without a separate action head. The task instruction and fixed camera calibration start the conversation. Each turn adds images, gripper poses and openings, and feedback on the last command. The model can update its memory, reason and direct one or both arms. An executor translates commands into joint movements.

\paragrapht{Inference.}
\label{sec:worv0:serving}
Because robot commands are text, \method runs on the same vLLM~\citep{kwon2023vllm} inference engine as a multimodal chat model. Prefix caching avoids repeated computation over the conversation history. With multi-token prediction, it can verify up to three draft tokens in one pass, reducing decoding steps when drafts are accepted.

\subsection{Reasoning and Memory}
\label{sec:worv0:reasoning}

As an episode unfolds, \method records facts that may inform later decisions, even after the original evidence disappears from view.
It draws on these records together with new observations to interpret the current situation, assess the outcome of previous actions and revise its plan.

\paragrapht{Recording evidence.}
In \cref{fig:sample}a, identical covers swap places. After each swap, the expert writes the new location of the cover hiding the cube in a \texttt{memory} entry. These entries preserve information that the current observation alone cannot provide.

\paragrapht{Choosing a subtask.}
At 9\,s the expert uses that record to identify the correct cover (\texttt{think}) and sets the goal of lifting it (\texttt{plan}). A plan can span several commands. The model omits fields it does not need.

\paragrapht{Grounding and feedback.}
For a spatial target, the model uses camera calibration to convert a pixel and estimated height into a point in the robot frame~\citep{hu2026roma}. It writes the motion in centimetres in the \texttt{act} field. On the next turn it can check the wrist image and finger gap. If the grasp holds, the lift can continue. If the object slips, the model can command another approach (\cref{app:details}).

\subsection{\ak}
\label{sec:worv0:action}

A robot can plan a lift before closing its fingers but may need feedback midway through the motion. Writing every control step in text makes long motions expensive to describe. Issuing one pose per response requires another model call at every waypoint. With \ak, a single response specifies a sequence of gripper poses for each arm and a shared deadline for the next observation (\cref{fig:ak}). The executor can request an earlier decision when an event occurs.

\paragrapht{Path.}
Each key gives an absolute pose in the robot frame, independent of the camera view. The executor joins \texttt{pass} waypoints and the following \texttt{stop} into one continuous motion. The hand can pass above an obstacle and stop at the grasp pose. Neither key alone triggers a model call. A \texttt{touch} key slows the final approach.

\begin{figure*}[t]
  \centering
  \includegraphics[width=\textwidth]{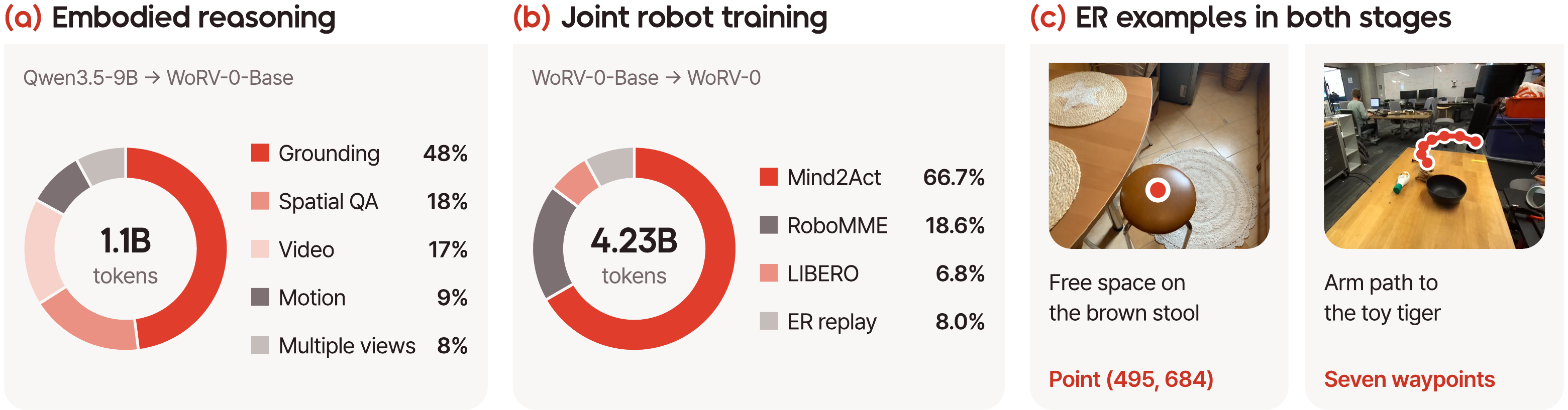}
  \caption{\textbf{Training WoRV-0.} Token shares for Base (a) and joint training (b). Both use embodied reasoning (ER) examples (c).}
  \label{fig:base}
\end{figure*}

\paragrapht{Motion timing.}
With \texttt{@auto}, the executor chooses the shortest feasible duration under the robot's motion limits. All \texttt{pass} keys use this mode. The model only needs to specify an arrival time when the task requires one. For instance, \texttt{@10} requests arrival at a moving block's predicted position 10 control steps after the decision. Two arms can also synchronise their arrivals.

\paragrapht{Decision timing.}
The model sets an observation deadline in control steps (20\,Hz in LIBERO and RoboMME, 30\,Hz in Mind2Act World). At 20\,Hz, changing \texttt{next 8} to \texttt{next 20} shifts the next call from the reach (0.4\,s) to finger closure (1\,s) without changing the motion. At either call, \texttt{continue} preserves the remaining motion on its original clock. The model can also hold position or issue new poses (\cref{tab:action_syntax}).

For example, \texttt{g0.00 wait grip} delays the lift until the fingers settle. The executor can then start lifting and request a decision at the next observation. In \cref{fig:ak}c this occurs at step 18, two steps before the deadline. Exhausting the plan or rejecting a target also triggers a call.

\section{Learning from Simulated Experience}
\label{sec:data}

The response format in \cref{sec:worv0} poses a problem for data collection. A completed trajectory makes it easy to tell which attempt succeeded. To teach the robot when to retry, however, we need to identify the first observation that revealed the failure. We generate the trajectory and its decision labels together so that each response can be learned from the history available at that point.

\subsection{Generating Expert Demonstrations}
\label{sec:data:engine}

\paragrapht{Choosing the next action.}
Our reactive experts use behaviour trees~\citep{colledanchise2019behavior}. A shared record, the blackboard, stores observations about the scene and the arms. At each decision the expert checks which goals already hold and selects an action to establish the next missing precondition. Each new observation triggers a fresh check. For example, placing the blue block in \cref{fig:overview} requires both knowing where it belongs and holding it securely. After the colours disappear, the expert tracks the slot using its initial position and the rotation of the tray. If the block slips, the expert returns to grasping while retaining its estimate of the slot's location. If the block is already in place, it can skip both motions.

\paragrapht{Turning a decision into supervision.}
At each decision, we pair the observation history with the expert's memory updates, inferences, plan and \ak commands. The tree and its skill calls are internal to the expert. The model learns to produce the gripper poses, timing and observation deadline that the executor accepts directly. The same executor runs these commands during generation, replay and deployment. A single observation can support several later decisions. In \cref{fig:sample}, the expert updates the target location as the covers move. When it is time to grasp, that record identifies the cover and the current image determines where to reach. After the fingers close, the measured gap provides evidence about the grasp. Each fact enters the record when the expert can first observe or infer it.

\paragrapht{What the policy can observe.}
The reactive expert can query simulator poses, joint states and contacts. We design labels that the policy can infer from images, calibration and robot feedback. When the wrist image and finger gap show a missed grasp, we record a new plan from the current state. We vary the wording of labels while preserving the order of events.

\paragrapht{Checking a demonstration.}
We remove observations after a decision and regenerate its label. A change reveals a dependence on future evidence. Separately, we replay recorded commands to check that the motions produce the intended task outcomes. We can generate new layouts and event sequences without annotating individual trajectories by hand.

\subsection{Training Domains and Data Composition}
\label{sec:data:checks}

\begin{sidetable}[H]
  \caption{\textbf{Robot training data.} Candidates are LIBERO recordings, RoboMME scenes and Mind2Act layouts. Tasks and passes refer to retained demonstrations.}
  \label{tab:data}
  \centering
  \tablestyle[3pt]\footnotesize
  \begin{tabularx}{\linewidth}{Lrrrr}
    \toprule
    Domain & Tasks & Candidates & Retained & Passes \\
    \midrule
    LIBERO & 40 & 15{,}737 & 8{,}963 & 4 \\
    RoboMME & 16 & 15{,}987 & 15{,}939 & 3 \\
    Mind2Act World & 28 & 1{,}730 & 1{,}492 & 10 \\
    \midrule
    Total & 84 & & 26{,}394 & \\
    \bottomrule
  \end{tabularx}
\end{sidetable}

We choose three domains that vary what the model must learn from its observations (\cref{tab:data}). LIBERO~\citep{liu2023libero} varies where to reach and grasp. We resample layouts while preserving the instruction and its spatial constraints. Of 8{,}963 demonstrations, 6{,}552 start in resampled scenes across 38 tasks, 386 at official starts and 2{,}025 partway through an expert attempt (\cref{app:layouts}). RoboMME varies how the robot learns what to do. An earlier cue can identify the target, a video can specify a motion, and the outcome of a previous action can determine whether to repeat it. Mind2Act World adds interactive rule discovery, motion prediction and coordinated manipulation. Our retained demonstrations cover 28 of its 30 tasks, while we evaluate on all 30 (\cref{app:coverage}).

\begin{table*}[t]
  \caption{\textbf{Embodied reasoning} (\%). High denotes high reasoning effort. Bold marks the best open model shown. See \cref{tab:er_full} for all models.}
  \label{tab:er_stages}
  \centering
  \tablestyle[4.7pt]
  \begin{tabularx}{\textwidth}{Lcrrrrrrrrr}
    \toprule
    Model & Thinking & \textbf{Avg.} & Point & RefSp. & RoboSp. & W2P & ERQA & EmbSp. & SAT & BLINK \\
    \midrule
    \modelgroup{11}{Embodied foundation models}
    ABot-ER-27B & \ding{55} & 72.5 & 61.3 & 65.0 & 72.7 & 76.4 & 50.5 & 82.6 & \best{82.0} & 89.5 \\
    RynnBrain-1.1-9B & \ding{55} & 72.3 & 62.3 & \best{68.0} & 71.4 & 77.8 & 47.2 & \best{83.2} & 77.7 & 91.1 \\
    Cosmos 3 Nano, 16B & \ding{55} & 69.3 & 71.3 & 51.8 & 65.7 & 70.4 & 47.0 & 81.8 & 73.3 & 92.7 \\
    Embodied-R1.5, 8B & \cmark & 68.7 & 72.8 & 53.3 & 72.6 & 73.9 & 41.5 & 76.8 & 72.3 & 86.3 \\
    \midrule
    \modelgroup{11}{Training stages (9B)}
    Qwen3.5-9B & \ding{55} & 66.5 & 68.8 & 51.7 & 68.3 & 65.0 & 45.0 & 76.4 & 69.7 & 87.1 \\
    \ours \textbf{WoRV-0-Base} & \ding{55} & \best{74.9} & \best{73.0} & 64.0 & \best{77.4} & \best{78.1} & \best{51.2} & 83.0 & 77.0 & \best{95.2} \\
    WoRV-0 & \ding{55} & 70.7 & 64.9 & 57.1 & 69.1 & 72.2 & 50.0 & 81.6 & 78.0 & 92.7 \\
    \apireference{11}
    \refscore{GPT-6 Astra} & \refscore{High} & \refscore{82.9} & \refscore{78.3} & \refscore{80.9} & \refscore{74.1} & \refscore{72.9} & \refscore{78.8} & \refscore{83.9} & \refscore{97.7} & \refscore{96.8} \\
    \refscore{GPT-6 Sol} & \refscore{High} & \refscore{75.8} & \refscore{77.1} & \refscore{67.4} & \refscore{67.2} & \refscore{64.6} & \refscore{65.5} & \refscore{81.3} & \refscore{92.0} & \refscore{91.1} \\
    \refscore{GPT-5.6 Sol} & \refscore{High} & \refscore{71.7} & \refscore{70.4} & \refscore{60.0} & \refscore{63.0} & \refscore{56.2} & \refscore{64.8} & \refscore{80.7} & \refscore{88.3} & \refscore{90.3} \\
    \bottomrule
  \end{tabularx}
\end{table*}

\begin{figure*}[!t]
  \centering
  \includegraphics[width=0.955\textwidth]{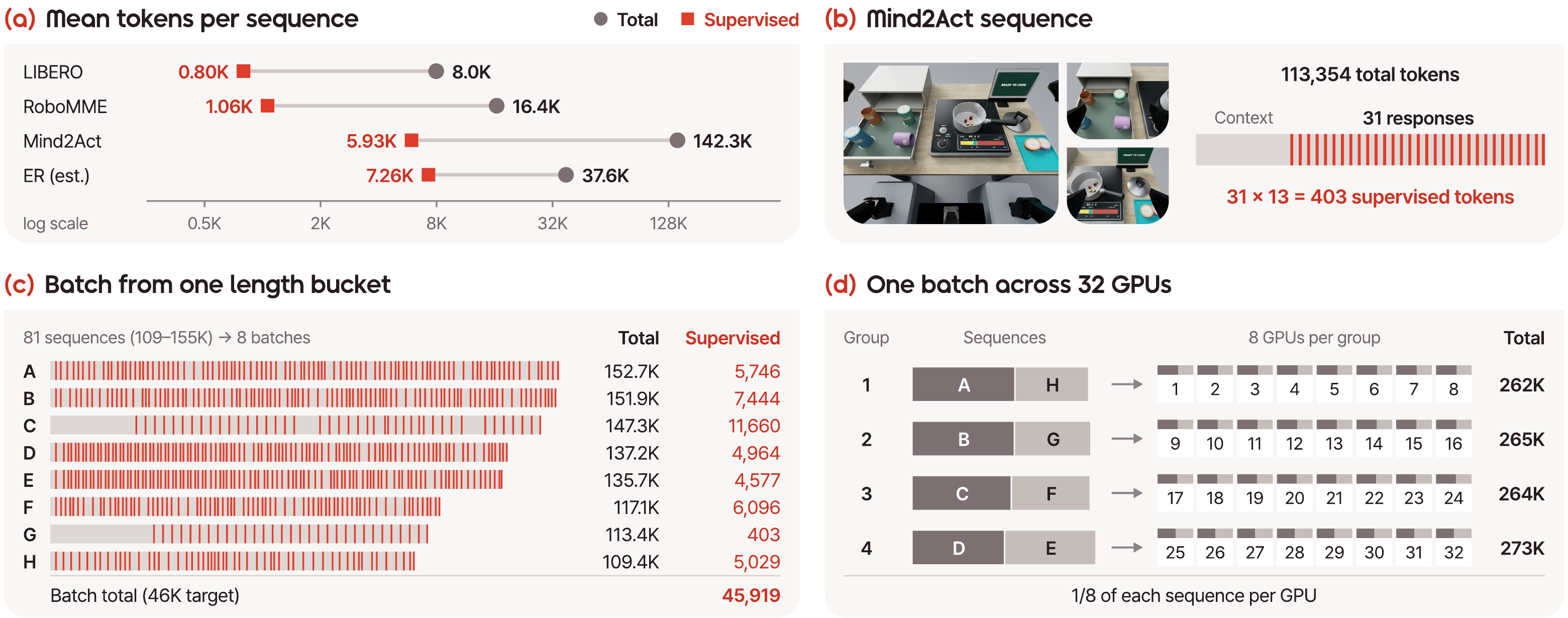}
  \caption{\textbf{Batching and parallel execution.} Panel (c) shows one of eight batches from the same length bucket. Each strip is a Mind2Act sequence, with ticks at response ends. Panel (b) shows G and (d) distributes A--H across four GPU groups.}
  \label{fig:lengthgroup}
\end{figure*}

\subsection{Training \method}
\label{sec:training}

\paragrapht{Building \methodbase.}
Placing an object requires identifying free space and locating the target across views. We train Qwen3.5-9B on 1.1B curated tokens from about 30 sources covering grounding, spatial questions, video, motion and multiple views (\cref{fig:base}). With thinking disabled, average accuracy on eight ER benchmarks rises from 66.5\% to 74.9\%. \methodbase leads the open models up to 30B shown in \cref{tab:er_stages}, 2.4 points above ABot-ER-27B and 0.9 below GPT-6 Sol at high reasoning effort.

\paragrapht{Joint robot training.}
We fine-tune all parameters of \methodbase on LIBERO, RoboMME and Mind2Act in a shared response format. To maintain spatial skills, we interleave ER examples, which account for 8\% of all tokens and a quarter of supervised tokens. Only response tokens contribute to the loss. Training spans 4.23B tokens over 5{,}698 updates (\cref{tab:recipe}).

\subsection{Efficient Long-Context Training}
\label{sec:long-context}

Mind2Act accounts for only 5.7\% of demonstrations but 66.7\% of training tokens because its episodes are long and we train on them for ten passes (\cref{fig:base}). On four tasks, every demonstration exceeds 384K tokens (\cref{app:coverage}). At the 278{,}192-token context limit, we carry forward the memory entries, the active plan and the ten most recent turns during both training and inference. Long sequences can contain very little supervision. In sequence G, for example, only 403 of 113K tokens contribute to the loss (\cref{fig:lengthgroup}b). We average the loss over supervised tokens in each update, so doubling their number halves the weight of each token. In an offline simulation with a fixed number of sequences per update, Mind2Act contributes 44.8\% of supervised tokens but receives only 17.3\% of the loss weight. Varying the batch size to target 46K supervised tokens per update restores its 44.8\% share (\cref{app:lengthgroup}). To balance computation as well, we bucket sequences by length before forming batches, since attention cost grows quadratically with length. Within each update, we distribute sequences across four groups of eight GPUs, assigning the longest remaining sequence to the group with the fewest tokens so far (\cref{fig:lengthgroup}c--d).

\section{Experiments}
\label{sec:experiments}

\subsection{Evaluation Setup}
\label{sec:setup}
\label{sec:experiments:setup}

We first test zero-shot transfer to memory tasks, then ask whether one \method checkpoint can learn these skills while matching manipulation specialists. We compare robot control VLMs with prompted general-purpose VLMs, vision-language-action models (VLAs) and world action models (WAMs). We report success on RoboMME~\citep{dai2026robomme}, LIBERO~\citep{liu2023libero} and LIBERO-PRO~\citep{zhou2025liberopro}. Mind2Act World~\citep{huang2026mind2act} assigns a score from 0 to 100 with partial credit for progress. Mind tests reasoning and Act tests execution of specified operations. In the Mind2Act (M2A) suite, each action outcome informs the next decision. Mind and Act each contribute 25\% to the overall score and M2A contributes 50\% (\cref{app:mindprotocol}).

\subsection{Do Manipulation Skills Transfer to Memory Tasks?}
\label{sec:experiments:transfer}
\begin{sidetable}[!t]
  \caption{\textbf{RoboMME} test success (\%). Columns cover Counting, Permanence, Reference and Imitation. Zero denotes zero-shot transfer and $1\times$ denotes about 1{,}600 demonstrations. Bold marks the best scores per family.}
  \label{tab:robomme}
  \centering
  \tablestyle[2.2pt]\footnotesize
  \begin{tabularx}{\columnwidth}{Lrrrrrr}
    \toprule
    Model & Demos & Cnt. & Perm. & Ref. & Imit. & \textbf{All} \\
    \midrule
    \modelgroup{7}{Robot control VLMs}
    PEAR, 27B & 0 & 5.0 & 16.0 & 46.0 & 7.0 & 18.5 \\
    PEAR-Go, 27B & 0 & 3.5 & 6.5 & 22.0 & 3.5 & 8.9 \\
    SPAR-9B-CoSFT & 0 & 0.0 & 1.5 & 7.0 & 2.0 & 2.6 \\
    \ours \textbf{\method} & 10$\times$ & \best{97.0} & \best{89.0} & \best{96.5} & \best{90.0} & \best{93.1} \\
    \midrule
    \modelgroup{7}{General-purpose VLMs}
    GPT-6 Astra & 0 & 87.5 & 97.0 & 99.0 & 85.0 & 92.1 \\
    \midrule
    \modelgroup{7}{VLAs and WAMs}
    $\pi_{0.5}$, no memory & 1$\times$ & 28.8 & 17.0 & 17.2 & 8.8 & 17.9 \\
    LTM-$\pi$ & 1$\times$ & 86.3 & 57.2 & 28.5 & 58.7 & 57.7 \\
    PonderPounce & 1$\times$ & 74.7 & 62.8 & 72.2 & 33.7 & 60.8 \\
    PonderPounce-WM & 1$\times$ & 84.8 & 68.8 & 72.0 & 44.0 & 67.4 \\
    GPS-VLA & 1$\times$ & 85.3 & \best{92.0} & 81.7 & 51.8 & 77.7 \\
    SimpleMemVLA & 1$\times$ & 87.5 & 67.3 & 79.7 & 84.8 & 79.8 \\
    \addlinespace[3pt]
    PonderPounce & 9$\times$ & 81.3 & 80.2 & \best{92.7} & 48.0 & 75.5 \\
    LTM-$\pi$ & 10$\times$ & \best{95.0} & 84.0 & 76.0 & \best{95.0} & \best{87.5} \\
    \bottomrule
  \end{tabularx}
\end{sidetable}

PEAR-Go solves 63.3\% of LIBERO-PRO trials, which vary objects, positions, instructions or goals (\cref{tab:libero}). In RoboMME, the relevant information can arrive well before the robot has to act. We evaluate PEAR-Go, PEAR and SPAR on the same 800 RoboMME test episodes without training on RoboMME or providing subgoal annotations. Each model receives the initial video on tasks that provide one (\cref{app:robosources}).

\paragrapht{Transfer depends on what the robot must remember.}
PEAR solves 18.5\% of episodes, PEAR-Go 8.9\% and SPAR-9B-CoSFT 2.6\% (\cref{tab:robomme}). All three perform best on Reference, where an earlier cue identifies the target or the order of actions. For PEAR, this suite alone accounts for 92 of its 148 successes. It solves 46.0\% of Reference episodes but only 9.3\% across the other three suites. Counting is particularly difficult. All three models score at most 5\%, while GPT-6 Astra achieves 87.5\% without training on RoboMME~\citep{jedlicki2026frontier}. Success under changes to a scene or instruction does not guarantee that a policy can track its own progress.

\subsection{Can a 9B Model Learn to Reason and Remember?}
\label{sec:experiments:main}
\begin{sidetable}[!t]
  \caption{\textbf{Mind2Act World} Clean scores. M2A denotes the Mind2Act suite combining reasoning and execution. Bold marks the best validation scores and the best test scores per family. Validation uses 900 trials. Test uses 450 for general-purpose VLMs and 4{,}500 for VLAs and WAMs.}
  \label{tab:mind2act}
  \centering
  \tablestyle[2.6pt]\footnotesize
  \begin{tabularx}{\columnwidth}{Llrrrr}
    \toprule
    Model & Split & Mind & Act & M2A & \textbf{Overall} \\
    \midrule
    \modelgroup{6}{Robot control VLMs}
    \ours \textbf{\method} & Val. & \best{56.7} & \best{43.0} & \best{17.7} & \best{33.8} \\
    \midrule
    \modelgroup{6}{General-purpose VLMs}
    GPT-6 Astra & Test & \best{55.9} & \best{44.6} & \best{13.3} & \best{31.8} \\
    DeepSeek V4.1 Flash & Test & 11.0 & 11.8 & 0.2 & 5.8 \\
    Gemini 4 Argon & Test & 5.7 & 13.2 & 0.1 & 4.8 \\
    \midrule
    \modelgroup{6}{VLAs and WAMs}
    HWM-0 & Test & \best{17.8} & \best{39.9} & \best{15.3} & \best{22.1} \\
    WAX & Val. & 15.0 & 35.6 & 8.3 & 16.8 \\
    DM0.5 & Test & 13.0 & 28.2 & 5.2 & 12.9 \\
    InternW0-$\Delta$ & Test & 6.0 & 20.9 & 4.9 & 9.2 \\
    $\pi_{0.5}$ & Test & 6.6 & 16.7 & 6.2 & 8.9 \\
    X-VLA & Test & 2.1 & 23.2 & 0.9 & 6.8 \\
    GR00T-N1.7 & Test & 0.5 & 8.4 & 0.3 & 2.4 \\
    \bottomrule
  \end{tabularx}
\end{sidetable}
\paragrapht{Success across four forms of memory.}
With 16K RoboMME demonstrations in joint training, \method solves 745 of 800 test episodes (93.1\%). Success reaches at least 89\% in every suite. In particular, the model succeeds on 97.0\% of Counting episodes and 90.0\% of Imitation episodes. These tasks demand different uses of history. In Counting, the robot must update its record as actions succeed or fail. In Imitation, it must retain how another agent performed the task before it takes its first action~\citep{dai2026robomme}.

\paragrapht{Comparison at a similar data scale.}
We also compare with policies trained on roughly ten times the original 1,600 demonstrations. LTM-$\pi$~\citep{sun2026ltm} scores 87.5\% overall. The largest difference is on Reference, where \method scores 96.5\% and LTM-$\pi$ scores 76.0\%. On Imitation the ordering reverses (90.0\% vs.\ 95.0\%). Remembering which object an earlier cue identified and reproducing how it was manipulated remain distinct challenges.

\ifdefined\ispreprint\clearpage\fi

\paragrapht{The largest gap is on Mind.}
On the same 900 Clean validation layouts, \method scores 33.8 overall versus 16.8 for WAX~\citep{sun2026wax}. The two models differ by 41.7 points on Mind (56.7 vs.\ 15.0). The gap is smaller on Act (43.0 vs.\ 35.6) and on M2A (17.7 vs.\ 8.3).

\paragrapht{Using earlier evidence.}
In \cref{fig:rollouts}a, a display first assigns values to symbols and later presents an expression. The model retrieves the assignments, computes 796 and plans a sequence of three key presses. In \cref{fig:rollouts}b, the robot must discover a mapping between four buttons and the directions of a slider. It observes that button three moves the slider right. After the slider resets, it uses that observation to move toward a new target. When it needs to move up, the model identifies the only button it has yet to map, tries it and records the result. The reset clears the effect of the exploratory button presses on the slider, but the model can still use what it learned from them.

\subsection{Can One Model Match Manipulation Specialists?}
\label{sec:experiments:speed}
\begin{sidetable}[!t]
  \caption{\textbf{LIBERO and LIBERO-PRO} success rates (\%). Perturbations change objects, positions, language or tasks. Bold marks the best scores per family.}
  \label{tab:libero}
  \centering
  \tablestyle[1.9pt]\footnotesize
  \begin{tabularx}{\columnwidth}{Lrrrrrr}
    \toprule
    & & \multicolumn{5}{c}{LIBERO-PRO} \\
    \cmidrule(l){3-7}
    Model & LIBERO & Obj. & Pos. & Lang. & Task & \textbf{Avg.} \\
    \midrule
    \modelgroup{7}{Robot control VLMs}
    PEAR, 27B & 73.4 & 60.2 & 57.5 & 73.3 & 57.4 & 62.1 \\
    PEAR-Go, 27B & 76.5 & 59.7 & 56.7 & 73.7 & \best{63.0} & 63.3 \\
    \ours \textbf{\method} & \best{89.8} & \best{70.0} & \best{67.3} & \best{87.0} & 61.9 & \best{71.5} \\
    \midrule
    \modelgroup{7}{General-purpose VLMs}
    GPT-6 Astra & 77.5 & \na & \na & \na & \na & 73.1 \\
    \midrule
    \modelgroup{7}{VLAs and WAMs}
    OpenVLA-OFT & 97.1 & 27.6 & 5.8 & 59.0 & 0.6 & 23.3 \\
    $\pi_0$ & 94.2 & 90.5 & 0.0 & 90.5 & 0.0 & 45.3 \\
    OpenVLA & 76.5 & \best{93.0} & 0.0 & 97.3 & 0.0 & 47.6 \\
    HABILIS Brain 0 & \best{99.6} & 71.9 & 18.1 & 93.0 & 21.5 & 51.1 \\
    RLDX-1.1 & 97.0 & 83.5 & 11.1 & 97.5 & 16.6 & 52.2 \\
    $\pi_{0.5}$ & 97.7 & 87.5 & 27.6 & 96.4 & 26.7 & 59.6 \\
    SANA-Robot-AR & \na & 89.0 & \best{47.7} & \best{98.1} & \best{37.7} & \best{68.1} \\
    \bottomrule
  \end{tabularx}
\end{sidetable}
\paragrapht{Familiar tasks.}
The same checkpoint solves 89.8\% of 2{,}000 standard LIBERO trials~\citep{liu2023libero}, compared with 73.4\% for PEAR and 76.5\% for PEAR-Go (\cref{tab:libero}). The widest margin over PEAR-Go comes on LIBERO-Long, where the robot must complete several operations in sequence (83.0\% vs.\ 52.0\%). PEAR-Go leads on LIBERO-Object (98.2\% vs.\ 89.0\%).

\paragrapht{Changing the scene or the instruction.}
Across 8{,}000 LIBERO-PRO trials~\citep{zhou2025liberopro}, \method scores 71.5\%, ahead of PEAR by 9.4 points and PEAR-Go by 8.2. GPT-6 Astra scores 73.1\%~\citep{si2026pyruacoder}. Concurrent work SPAR-9B~\citep{zhang2026spar} reports 80.25\% in fast mode. When the scene changes, \method leads PEAR-Go by 10.3 points on object changes and 10.6 on position changes. Two changes to the instruction have different effects. When the wording changes but the goal stays fixed, \method leads PEAR-Go by 13.3 points. When the scene stays fixed but the instruction specifies a different goal, PEAR-Go leads by 1.1 points.

\subsection{Training and Inference Efficiency}
\label{sec:efficiency}

\paragrapht{Robot training.}
Joint supervised training from \methodbase across all three domains takes 401 H200 GPU-hours. For reinforcement learning on LIBERO alone, PEAR uses 33K H100-hours (about $82\times$ as many GPU-hours) and PEAR-Go uses 3K B200-hours~\citep{chen2026peargo}. These totals count GPU-hours across different accelerator types (\cref{app:timing}).

\ifdefined\ispreprint\clearpage\fi
\paragrapht{Token usage and prefix caching.}
Across all 8{,}000 LIBERO-PRO episodes, \method generates 1.73K tokens per episode, versus 14.4K for PEAR-Go and 72K for PEAR~\citep{chen2026peargo}. On the input side, because \method runs as a multi-turn conversation, each call appends the new observation to an unchanged prefix of prior turns; across all 856 calls in our 60 timed trials, prefix caching hits 93.8\% of input tokens, leaving prefill largely to the newly appended turn.

\begin{sidetable}[!t]
   \caption{\textbf{LIBERO-PRO inference} (means over 60 episodes). Calls and generated tokens are per episode; PEAR
    and RoMA follow \citep{hu2026roma}. Bold marks the best values.}
  \label{tab:latency}
  \centering
  \tablestyle[2pt]\footnotesize\renewcommand{\arraystretch}{1.4}
  \begin{tabularx}{\columnwidth}{Lrrrrr}
    \toprule
    Model & H100s & Calls & Tokens & s/call & s/ep. \\
    \midrule
    PEAR 27B & 2 & 13.5 & 44{,}000 & 42.23 & 568.1 \\
    PEAR-Go 27B & 2 & 19.5 & 12{,}466 & 7.35 & 143.5 \\
    RoMA 27B & 2 & 23.1 & 8{,}700 & 4.75 & 109.9 \\
    GPT-6 Astra & \na & \best{12.3} & 10{,}293 & 18.18 & 223.0 \\
    \ours \textbf{\method} & 1 & 14.3 & \best{1{,}858} & \best{0.48} & \best{6.78} \\
    \bottomrule
  \end{tabularx}
\end{sidetable}

\paragrapht{Model time.}
Across 60 LIBERO-PRO episodes, \method averages 6.78 seconds of model time per episode on one H100 (\cref{tab:latency}). For PEAR on two H100s, \citet[Table~6]{hu2026roma} report a mean of 568.1 seconds per episode across the same 60 tasks, about $84\times$ as long.

We also timed PEAR-Go on two H100s over the same 60 trials as \method, summing input processing and generation time across calls. PEAR-Go averages 143.5 seconds per episode. With a mean of 1,858 generated tokens per episode, \method produces about one seventh as much text as PEAR-Go on these trials. Most of the $21\times$ difference comes from time per call. PEAR-Go makes $1.4\times$ as many calls per episode (19.5 vs.\ 14.3), but each call takes $15\times$ as long on average (7.35 vs.\ 0.48 seconds). Median model time per episode is 2.98 seconds for \method and 113.6 for PEAR-Go. On the same tasks, GPT-6 Astra makes the fewest calls (12.3) but takes 223.0 seconds per episode through its API.

\ifdefined\ispreprint\newpage\fi
\section{Discussion and Limitations}

\paragrapht{What to record in a demonstration.}
The same physical action can require different reasoning depending on when and how the relevant information becomes available.
A robot may identify a grasp target from the current observation, recall a target identified by an earlier cue or infer which object to grasp from the outcome of a previous interaction.
Recording when the expert acquires this information and how it guides subsequent decisions provides supervision for both memory and reasoning.
Varying the availability of such information offers a way to introduce different cognitive demands into existing manipulation tasks while preserving their physical goals.

\paragrapht{Combining reasoning and action.}
Although \method performs relatively well on tasks that primarily require reasoning or manipulation, its performance drops considerably when both capabilities are required.
On Mind2Act World, \method scores 56.7 on Mind and 43.0 on Act, compared with only 17.7 on the combined Mind2Act suite.
This gap suggests that coordinating reasoning and execution remains a challenge.
For example, even an accurate prediction of a moving target's future position can lead to a failed placement if the arm arrives too early or too late. Such errors can accumulate over successive actions, particularly in the combined suite, where tasks tend to involve longer interactions~\citep{huang2026mind2act}.
Bridging the gap between reasoning and execution over extended interactions remains a key direction for future research.

\paragrapht{Scope of transfer.}
The evaluation of \method spans three simulation domains, all of which are represented in the training data.
Within these domains, LIBERO-PRO tests generalisation to changes in object layouts and task goals while keeping the robot and its control interface fixed.
Transferring these capabilities to physical robots introduces additional challenges, particularly for tasks that require precise timing.
In Mind2Act World, the simulator pauses while the model generates a response, whereas in physical environments, the scene continues to evolve during inference.
An important direction for future work is to evaluate how well \method generalises across robot embodiments and coordinates reasoning and action under real-time constraints.

\section{Conclusion}
\label{sec:conclusion}

We have shown that a compact vision-language model can learn to remember, reason and act during robotic manipulation through supervised learning on simulated experience. \method brings these capabilities together in a single 9B model that controls robots through its native text interface.

A central idea behind \method is that demonstrations can teach a model how to make decisions as well as how to move. The evidence that determines a robot's next action may have appeared many steps earlier, or the robot may have to act to discover it. Our data engine records what an expert learns through interaction, which facts it carries forward and how new evidence changes its plan. At each decision, the expert can draw only on information available up to that point. We train \method to express its reasoning and the resulting motion in a single response. With \ak, the model can plan several movements ahead while deciding when to observe the scene again. It can then use that observation to continue or revise a movement already in progress.

With 26K simulated demonstrations and 401 H200 GPU-hours of supervised robot training, a single checkpoint achieves 93.1\% success on RoboMME, scores 33.8 on the Mind2Act World Clean validation split and reaches 71.5\% success on LIBERO-PRO. These evaluations ask the same model to track events over time, infer rules through interaction and adapt its movements to changes in the scene or instruction. On LIBERO-PRO, \method outperforms PEAR by 9.4 percentage points while using roughly $1/82$ of its reported robot training GPU-hours and $1/84$ of its reported model time per episode.

These results raise a natural question. \emph{How far can native robot control scale with the breadth and complexity of simulated experience?} The 84 tasks studied here vary in how long the robot must retain what it learns and how often it must revise its plan. Our data engine lets us vary these demands even when the physical goal stays fixed. This opens a way to test which kinds of experience help a robot apply what it has learned to unfamiliar tasks.

\newpage

\ificmlshowauthors
  \onecolumn
\begingroup
\iftechreport
  \clearpage
  \titlespacing*{\section}{0pt}{15pt}{9pt}
  \titlespacing*{\subsection}{0pt}{9pt}{6.5pt}
  \small
\fi
\hypertarget{credits}{}
\section*{Author Contributions}
\begingroup
\setlength{\parindent}{0pt}
\setlength{\parskip}{2pt}
\iftechreport
  \setlength{\parskip}{3.5pt}
  \let\creditsup\textsuperscript
  \renewcommand{\textsuperscript}[1]{\smash{\creditsup{#1}}}
\fi
\newcommand{\creditpending}{\textcolor{red}{\textbf{[TBD]}}}
\newcommand{\orderpending}{\ifdraftnotes\quad{\small\normalfont\textcolor{red!75!black}{[Author order TBD]}}\fi}
\newcommand{\proposedcredit}[1]{%
  \ifdraftnotes
    \noindent\textcolor{red!75!black}{\small\textbf{Proposed wording for individual approval}}\quad\textbf{[Name]} #1\par
  \fi}

\subsection*{Project Lead}
\textbf{Suhwan Choi}\textsuperscript{\coremark} led the WoRV-0 project, defining its research direction and model capabilities. He developed WoRV-0-Base and led the design of the data engine and Adaptive Keypose. He designed the joint training mixture, developed the long-context training infrastructure and token-budget batching, and led model training and evaluation.

\subsection*{Core Contributors}
\textbf{Jaeyoon Jung}\textsuperscript{\coremark} helped shape the research direction and led the RoboMME experiments. He contributed to Adaptive Keypose development, training data format refinement, and reasoning annotations. He also conducted multi-task training experiments and analyzed failure modes on RoboMME and Mind2Act World.

\textbf{Seonghu Jeon}\textsuperscript{\coremark} led the LIBERO-PRO experiments. He refined the training data format for LIBERO, analyzed failure modes, and conducted ablation studies on Adaptive Keypose. He also led the project's overall branding, typography, and visual design.

\textbf{Woojin Cheong}\textsuperscript{\coremark} helped conduct the Mind2Act World experiments and analyzed failure modes. He improved the Mind2Act expert and training data format to better connect memory, reasoning, and planning, and conducted ablations on their integration with \ak in Mind2Act World.

\textbf{MinSeo Kim}\textsuperscript{\coremark} improved the LIBERO expert used to generate training demonstrations, trained and evaluated LIBERO models, and analyzed failure modes on LIBERO-PRO. She also contributed to figures and manuscript writing.

\subsection*{Contributors}

\textbf{Tongmin Kim} contributed to research discussions, Adaptive Keypose experiments, and manuscript depvelopment.

\textbf{Jin Hyeon Kim} contributed to research discussions, manuscript development, and the review of Adaptive Keypose experiments.

\textbf{Junsu Kim}
contributed to research discussions, Mind2Act World evaluation, and manuscript review.

\textbf{Kyochul Jang}
contributed to research discussions, manuscript development, and review of effective long-term training.

\textbf{Junhyeok Choi} contributed to research discussions, manuscript development, and the survey of reasoning and action benchmarks.

\textbf{Hyunkoo Lee} contributed to the guidelines for reasoning labels, research discussions, and manuscript development.

\subsection*{Research Supervision}

\textbf{Seungryong Kim}\textsuperscript{\dag} advised the project and supervised participating researchers.

\textbf{Youngjae Yu}\textsuperscript{\dag} advised the project and provided detailed feedback on the experiments and manuscript.

\textbf{Sunghwan Hong}\textsuperscript{\coremark\,\dag} provided extensive research feedback throughout the project, advising on research strategy, evaluation and the framing of the paper.

\textbf{Yunsung Lee}\textsuperscript{\coremark\,\dag} initiated and led the research programme behind WoRV-0, set its high-level direction and milestones, coordinated the teams and supervised the research.

\section*{Acknowledgements}
We are especially grateful to \textbf{Chris Choi}, CEO of MAUM.AI, for championing and supporting this research. We thank \textbf{Junggun Lee}, \textbf{Sunhoo Kim}, \textbf{Myunchul Joe}, \textbf{Sungmin Kim}, \textbf{Taeseok Kim}, \textbf{Minjae Ko} and \textbf{Samwoo Seong} for supporting the broader research programme across robot systems, data collection, simulation and partnerships. We also thank \textbf{Jihun Moon}, \textbf{Chaeyun Kim}, \textbf{Sungwoong Kim}, \textbf{Jisang Han}, \textbf{Giyeong Oh}, \textbf{Junyoung Seo} and \textbf{Jaewoo Jung} for helpful discussions and insights.
We thank \textbf{Jiwon Kang} and \textbf{Jaeeun Lee} for their help organising the early data annotation effort.

This work was supported by Institute of Information \& communications Technology Planning \& Evaluation (IITP) grant funded by the Korea government (MSIT) (No. RS-2026-25522885, Development of a World Foundation Model for Training and Deployment of Physical AI Systems).
\par\endgroup
  \endgroup
\fi

\iftechreport\else
  \begingroup\small
\section*{AI Use Statement}
We used coding agents to implement and review data pipelines, run experiments, inspect demonstrations, and draft and edit this report.

\section*{Impact Statement}
Simulated demonstrations may make research on robot control more accessible to groups with limited access to physical robots. Our evaluations are confined to simulation. Deployment on physical robots would require separate safety testing under real operating conditions.

  \par\endgroup
\fi
\ificmlshowauthors
  \twocolumn
\fi

\clearpage
\ifdefined\ispreprint
  \setlength{\bibsep}{4pt plus 0.5pt}
\fi
\bibliography{main}
\iftechreport\bibliographystyle{ieeenat_fullname}\else\bibliographystyle{icml2027}\fi

\newpage
\appendix
\onecolumn
\raggedbottom 
\floatplacement{table}{H}
\floatplacement{figure}{H}
\FloatBarrier
\section{Robot Control Interface and Execution}
\label{app:details}
\begingroup\small

\subsection{Following a Target through an Episode}
At each decision the reactive expert traverses the behaviour tree from the root. Each postcondition--precondition--action unit checks the goal first. If it is unmet, a sequence establishes the preconditions and executes the action. A shared record of the current scene and robot state, the blackboard, connects the units.

The expert records the position of the cover hiding the green cube after each swap (\cref{fig:sample}). At 9\,s, it uses the last recorded position to choose the cover and the current image to guide the grasp. At 10.9\,s, the finger gap indicates a grasp and \texttt{continue} lets the lift finish.

\begin{samplebox}
\setlength{\tabcolsep}{3pt}\renewcommand{\arraystretch}{1.05}
\begin{tabular}{@{}>{\raggedleft}p{0.085\textwidth}>{\raggedright\arraybackslash}p{0.875\textwidth}@{}}
\role{system} & You are WoRV-0. One Franka Panda arm. Decide when the last act's time is up ... Robot base cm, +z up.\\
 & front K 500 500 500 500 C 91.5 0 40 R 0 0.89443 -0.44721 1 0 0 0 -0.44721 -0.89443\\[3pt]
\role{9 s} & \hl{act:} 62.3 4.2 20.0 0.965 0.261 0.000 0.261 -0.965 0.000 stop @auto|62.3 4.2 6.3 = stop @auto g0.00 wait grip|62.3 4.2 20.0 = stop @auto ; next 20\\[3pt]
\role{10.9 s} & \hl{act:} continue ; next 20\\
\end{tabular}
\end{samplebox}

\paragrapht{Execution feedback.}
For each arm, we report the gripper-tip position in centimetres relative to the robot base, the first two columns of its rotation matrix, and the gripper opening from 0 (closed) to 1 (open).
The \texttt{last:} field describes the outcome of the preceding command, including the finger gap and the distance to the target.
For example, \texttt{close blocked} indicates that the fingers met resistance.
The system prompt bounds the interval between decisions to 0.1--1.0\,s by default and 0.1--0.5\,s for reactive tasks.
The model can end an episode with \texttt{done} or \texttt{abort}.

\subsection{Calibrated Grounding}
\label{sec:worv0:grounding}

To convert a point in an image into a target the arm can reach, we provide each camera's calibration as text, following RoMA~\citep{hu2026roma}.
For fixed cameras, the calibration appears once in the system prompt.
For wrist cameras, it changes with the arm pose and accompanies each new frame.

Let $C$ be the optical centre in robot-base coordinates, $R$ the rotation from camera to base, and $(f_x,f_y,c_x,c_y)$ the camera intrinsics written after \texttt{K} on a grid normalised to $[0,1000]$.
For a predicted pixel $(x,y)$ and target height $h$, the model writes the intersection of the camera ray with the plane at height $h$ (\cref{fig:sample}).
The ray direction $d$ and target $p$ are
\[
d = R\begin{bmatrix}(x-c_x)/f_x\\ (y-c_y)/f_y\\ 1\end{bmatrix},
\qquad p = C + \frac{h-C_z}{d_z}\,d .
\]
Both $p$ and $C$ are in centimetres, the units used for the gripper state and the action.

\subsection{\ak Syntax}
\label{app:action}

We omit the format prefix in the examples. For two arms, we write \texttt{act: <arm> ; <arm> ; next <n>}.
A single-arm command omits the second arm.
Each arm accepts \texttt{hold}, \texttt{continue}, or a sequence of keyposes separated by \texttt{|}.
The model can append keyposes to \texttt{continue} to extend the current plan.

The value $n$ sets the deadline in control steps, subject to the interval limit in the system prompt.
The executor requests an earlier decision if a wait ends, an arm exhausts its keyposes, or a target becomes unreachable.

\begin{table}[H]
  \caption{\textbf{Keypose fields and execution rules.}}
  \label{tab:action_syntax}
  \centering
  \tablestyle
  \begin{tabularx}{\textwidth}{lL}
    \toprule
    Field & Meaning \\
    \midrule
    pose & gripper tip in the robot base frame (cm, one decimal) and the first two rotation columns (three decimals); \texttt{=} repeats the group of the key before; \texttt{rest}, in place of pose and mode, returns to the start posture \\
    \addlinespace[2pt]
    mode & \texttt{pass}: go through without stopping; \texttt{stop}: come to rest at the keypose; \texttt{touch}: slow to a stop at a contact; \texttt{free}: a stop reached by a joint-space move \\
    \addlinespace[2pt]
    arrival & \texttt{@auto}: as fast as the robot's limits allow; \texttt{@n}: $n$ control steps after this decision \\
    \addlinespace[2pt]
    \texttt{g} & opening commanded on arrival, 0 (closed) to 1 (open) \\
    \addlinespace[2pt]
    wait & \texttt{wait grip}: until the fingers stop; \texttt{wait arm}: until the arm arrives; \texttt{dwell n}: for $n$ steps \\
    \addlinespace[2pt]
    \texttt{track} & velocity of a moving target; the hand reaches it and moves with it \\
    \addlinespace[2pt]
    \texttt{sync} & both arms arrive together \\
    \bottomrule
  \end{tabularx}
\end{table}
\par\endgroup

\clearpage
\section{LIBERO Layout Generation and Overlap Checks}
\label{app:layouts}

\begin{figure}[H]
  \centering
  \includegraphics[width=\textwidth]{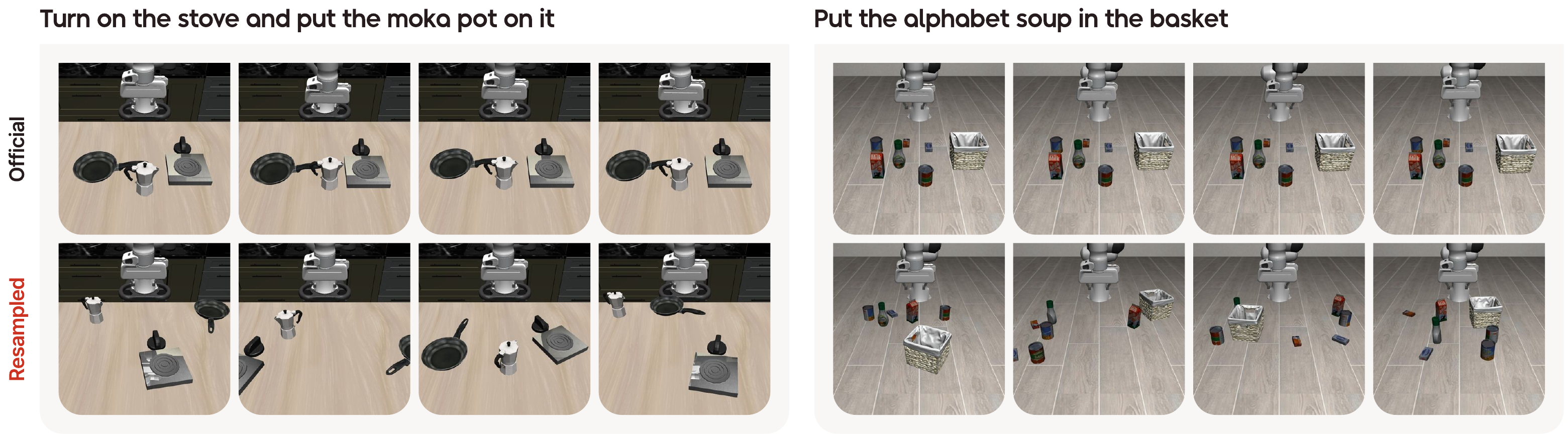}
  \caption{\textbf{LIBERO layouts.} Initial views from four training demonstrations per task and layout source.}
  \label{fig:layouts}
\end{figure}

\paragrapht{Resampling a scene.}
The 50 official starts for a task often place objects within centimetres of the same spot (\cref{fig:layouts}). We vary the reach targets while preserving the instruction. We move objects with their supports or containers and keep objects linked by spatial relations together. We sample free groups uniformly over the reachable tabletop, keeping doors and drawers facing the robot. We reject overlaps, occluded goals, reversed left--right relations and scenes where a look-alike better fits the instruction. The expert plans a new trajectory for each scene and can reuse object-relative contact poses from official demonstrations alongside synthetic grasps.

\begin{figure}[H]
  \centering
  \includegraphics[width=.62\textwidth]{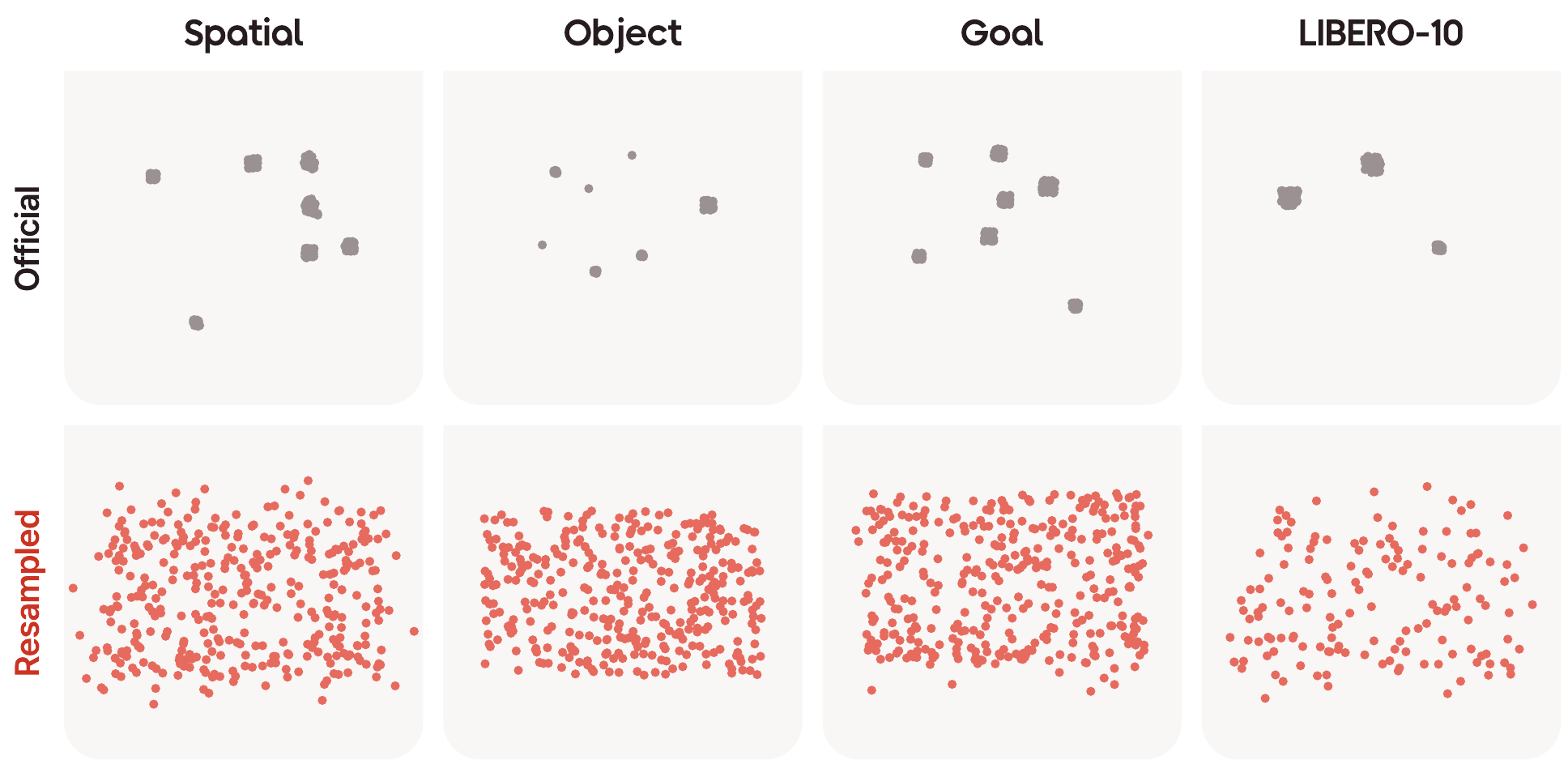}
  \caption{\textbf{Starting positions.} Each column compares 50 official demonstrations with 50 randomly selected resampled training demonstrations at the same scale. Each dot marks one object or fixture.}
  \label{fig:spread}
\end{figure}

\paragrapht{Position spread.}
We compare the 6{,}552 resampled demonstrations used for training with the 50 official demonstrations for each of the same 38 tasks. The two remaining tasks, retrieving a bowl from the table centre or the top drawer, have no resampled training examples. For each object or fixture, we compute the root mean square distance from its mean starting position on the tabletop, then average these distances within each task. Spread increases on all 38 tasks, with the median rising from 1.1 to 28.8\,cm (\cref{fig:spread}).

\paragrapht{Layout overlap.}
For the 6{,}552 newly sampled layouts in the LIBERO training mixture, we checked the first 50 LIBERO-PRO starts per task and perturbation. We align movable objects by name, goal argument and name suffix, then measure the largest planar displacement across corresponding objects. None of the 8{,}000 starts had a newly sampled layout of the same task within 2\,cm. At 4\,cm, 27 starts met the threshold (10 object, 7 language and 10 task changes). Official and intermediate starts share the benchmark's starting distribution and are excluded from this check. The test does not compare orientations, appearance or instructions.

\clearpage
\section{Training and Inference Details}
\label{app:compute}
\begingroup\small
\setlength{\intextsep}{7pt}
\subsection{Training Recipe}
Both stages use AdamW ($\beta_1=0.9$, $\beta_2=0.95$), zero weight decay and gradient clipping at norm 1. After a 250-step warmup, we hold the peak learning rate until the final 10\% of updates. Over this interval the rate falls to 1\% of its peak, with decay proportional to the square root of elapsed progress.

\begin{table}[H]
  \caption{\textbf{Training hyperparameters.}}
  \label{tab:recipe}
  \centering
  \tablestyle[5pt]\footnotesize
  \begin{tabular*}{\linewidth}{@{\extracolsep{\fill}}lrrrrr@{}}
    \toprule
    Stage & Updates & Batch size & Max length & Peak LR & Vision LR \\
    \midrule
    Reasoning & 4{,}235 & 262K tokens & 8K & $4\times10^{-6}$ & $8\times10^{-7}$ \\
    Robot & 5{,}698 & 46K labelled tokens & 278{,}192 & $2\times10^{-5}$ & $4\times10^{-6}$ \\
    \bottomrule
  \end{tabular*}
\end{table}

\subsection{Batching and Sequence Parallelism}
\label{app:lengthgroup}
\paragrapht{Loss weights.}
Sequence G in \cref{fig:lengthgroup} contributes only $31\times13=403$ supervised tokens in 113{,}354 tokens because each of its 31 labelled responses simply continues the motion. The loss averages over supervised tokens within each update. Let $n_{ud}$ count supervised tokens from domain $d$ in update $u$, and let $n_u=\sum_d n_{ud}$. Over $U$ updates, the domain's mean loss weight $w_d$ and its share of supervised tokens $p_d$ are
\[
    w_d = \frac{1}{U}\sum_{u=1}^{U}\frac{n_{ud}}{n_u},
    \qquad
    p_d = \frac{\sum_{u=1}^{U} n_{ud}}{\sum_{u=1}^{U} n_u}.
\]
Equalising $n_u$ makes $w_d=p_d$ before optimiser and learning-rate effects. We use recorded counts for robot sequences and estimate that 19.3\% of tokens in ER packs are supervised.

\paragrapht{Schedule comparison.}
We replay the schedule offline, counting each ER pack as one sequence. Both schedules use 112{,}455 sequences, including repeated demonstrations, context windows and ER packs. We shuffle and sort by total length within windows of about 256 updates. The fixed-count baseline splits the resulting order into 5{,}698 updates of 19 or 20 sequences. We average its statistics over ten shuffles. For training, we divide each window into blocks of about eight updates. Within each block, we shuffle sequences with a preference for those with more labels and assign each to the update with the fewest labels so far.

The 10th and 90th percentiles of supervised tokens per update are 11.7K and 145.3K with fixed counts. Targeting 46K labels narrows this range to 43.6K--49.8K while allowing 3--50 sequences per update at the same percentiles. Each domain's estimated loss weight then agrees with its label share to within 0.01 percentage points.

\paragrapht{Parallel execution.}
Within each update we assign the longest remaining sequence to the GPU group with the fewest total tokens. Each group packs sequences up to the context limit, preserves sequence boundaries and splits each sequence across eight GPUs~\citep{jacobs2023ulysses}. Groups synchronise after each forward pass.

\subsection{Training Cost and Inference Measurement}
\label{app:timing}
\paragrapht{Robot training.}
The 401 H200 GPU-hours cover joint training from \methodbase. We exclude data generation, evaluation and exploratory runs. PEAR and PEAR-Go report 33{,}000 H100-hours and 3{,}000 B200-hours for reinforcement learning, respectively~\citep{chen2026peargo}.

\paragrapht{Local inference.}
For \cref{tab:latency} we use the first trial of each of ten tasks in Spatial, Object and Goal under both position and task changes. We include failures in all 60 trials. Both models run one episode per vLLM engine at a time with prefix caching. \method uses one H100 and up to three draft tokens per step. PEAR-Go uses two H100s with tensor parallelism, full history, \texttt{xhigh} reasoning effort and OSMesa rendering.

We time input processing through decoding for each call, excluding simulation. Prompt tokenisation falls inside the timer for \method and outside for PEAR-Go. We count generated text with each model's tokeniser plus one end token per response. Per-call means weight each call equally (856 for \method and 1{,}172 for PEAR-Go).

\paragrapht{Remote inference.}
GPT-6 Astra uses the same 60 tasks with initial state 1~\citep{hu2026roma}, PEAR's prompt, actions and simulator, and maximum reasoning effort. We send the full history through OpenRouter to OpenAI's standard tier with up to six concurrent episodes. Times include network and provider delays. Output counts include reasoning tokens. The 736 calls required no retries.
\par\endgroup

\clearpage
\section{Embodied Reasoning Evaluation}
\label{app:er}
The embodied reasoning (ER) score is the unweighted mean accuracy across eight benchmarks. We evaluate Point-Bench (Point)~\citep{cheng2025pointarena}, RefSpatial (RefSp.)~\citep{zhou2025roborefer}, RoboSpatial (RoboSp.)~\citep{song2025robospatial}, Where2Place (W2P)~\citep{yuan2024robopoint}, Embodied Reasoning Question Answering (ERQA)~\citep{team2025gemini}, EmbSpatial (EmbSp.)~\citep{du2024embspatial}, Spatial Aptitude Training (SAT)~\citep{ray2025sat}, and the relative depth subset of BLINK~\citep{fu2024blink}.
The Thinking column shows whether thinking mode was enabled (\cmark) or disabled (\ding{55}) during evaluation. High denotes high reasoning effort for API models. Embodied-R1.5 always reasons. For Qwen and Gemma models with thinking enabled, we average four seeds before ranking.

Among 9B models, \methodbase scores 74.9\%, compared with 72.3\% for RynnBrain-1.1-9B~\citep{li2026rynnbrain}. We show the greedy Qwen3.5-9B baseline and the robot-trained \method for comparison and exclude both from the ranking.

\begin{table}[H]
  \caption{\textbf{Embodied reasoning by benchmark} (\%). Bold marks the best open model up to 30B per column.}
  \label{tab:er_full}
  \centering
  \scriptsize
  \setlength{\tabcolsep}{3.5pt}
  \renewcommand{\arraystretch}{1.1}
  \begin{tabularx}{\textwidth}{rLlcrrrrrrrrr}
    \toprule
    Rank & Model & Type & Thinking & Point & RefSp. & RoboSp. & W2P & ERQA & EmbSp. & SAT & BLINK & Avg. \\
    \midrule
    1 & Gemini 4 Argon & API & High & 87.7 & 93.1 & 83.7 & 88.8 & 87.2 & 88.0 & 98.3 & 98.4 & 90.7 \\
    2 & Gemini 4 Neon & API & High & 86.9 & 93.6 & 80.8 & 89.2 & 87.5 & 86.5 & 98.0 & 97.6 & 90.0 \\
    3 & Gemini 4 Hydrogen & API & High & 85.7 & 86.9 & 75.7 & 81.9 & 85.8 & 86.9 & 97.7 & 96.8 & 87.2 \\
    4 & GPT-6.2 Astra & API & High & 82.6 & 87.2 & 76.8 & 80.3 & 83.2 & 86.5 & 96.3 & 96.8 & 86.2 \\
    5 & GPT-6.2 Sol & API & High & 82.8 & 82.2 & 75.1 & 73.6 & 82.0 & 87.1 & 95.0 & 96.8 & 84.3 \\
    6 & Claude Fable 5.2 & API & High & 80.8 & 74.5 & 76.6 & 80.2 & 80.8 & 87.1 & 98.0 & 95.2 & 84.1 \\
    7 & GPT-6 Astra & API & High & 78.3 & 80.9 & 74.1 & 72.9 & 78.8 & 83.9 & 97.7 & 96.8 & 82.9 \\
    8 & Claude Opus 5.5 & API & High & 78.9 & 64.6 & 74.7 & 71.2 & 77.0 & 86.0 & 95.7 & 91.9 & 80.0 \\
    9 & RynnBrain-1.1-122B-A10B & open & \ding{55} & 72.3 & 79.0 & 72.0 & 78.1 & 51.7 & 85.0 & 79.7 & 92.7 & 76.3 \\
    10 & GPT-6 Sol & API & High & 77.1 & 67.4 & 67.2 & 64.6 & 65.5 & 81.3 & 92.0 & 91.1 & 75.8 \\
    \ours 11 & \textbf{WoRV-0-Base-9B} & ours & \ding{55} & 73.0 & 64.0 & \best{77.4} & \best{78.1} & 51.2 & 83.0 & 77.0 & \best{95.2} & \best{74.9} \\
    12 & Qwen3.8-27B & open & \cmark & 72.5 & 59.2 & 71.5 & 64.4 & \best{63.8} & \best{84.0} & \best{91.7} & 88.9 & 74.5 \\
    13 & Qwen3.6-27B & open & \cmark & 73.5 & 56.9 & 70.4 & 64.4 & 60.0 & 83.9 & 88.3 & 88.3 & 73.2 \\
    14 & ABot-ER-27B~\citep{ding2026abot} & open & \ding{55} & 61.3 & 65.0 & 72.7 & 76.4 & 50.5 & 82.6 & 82.0 & 89.5 & 72.5 \\
    15 & RynnBrain-1.1-9B & open & \ding{55} & 62.3 & \best{68.0} & 71.4 & 77.8 & 47.2 & 83.2 & 77.7 & 91.1 & 72.3 \\
    16 & Qwen3.6-35B-A3B & open & \cmark & 71.2 & 56.3 & 66.8 & 63.5 & 60.9 & 83.4 & 85.7 & 88.9 & 72.1 \\
    17 & GPT-5.6 Sol & API & High & 70.4 & 60.0 & 63.0 & 56.2 & 64.8 & 80.7 & 88.3 & 90.3 & 71.7 \\
    18 & PhysBrain 1.5-8B & open & \ding{55} & 71.4 & 46.5 & 74.3 & 71.2 & 51.2 & 81.4 & 82.7 & 92.7 & 71.4 \\
    19 & Gemma 4 31B & open & \cmark & 75.9 & 56.6 & 65.6 & 61.8 & 58.1 & 81.4 & 80.1 & 91.3 & 71.3 \\
    20 & Gemini 3.1 Pro & API & High & 73.4 & 55.7 & 57.8 & 52.3 & 68.8 & 84.3 & 88.7 & 88.7 & 71.2 \\
    21 & Qwen3.5-35B-A3B & open & \cmark & 70.8 & 52.1 & 68.5 & 58.9 & 59.2 & 83.3 & 87.2 & 87.3 & 70.9 \\
    \ours \na & \method & ours & \ding{55} & 64.9 & 57.1 & 69.1 & 72.2 & 50.0 & 81.6 & 78.0 & 92.7 & 70.7 \\
    22 & Claude Opus 5 & API & High & 64.6 & 45.4 & 68.5 & 55.6 & 68.8 & 81.5 & 89.7 & 85.5 & 69.9 \\
    23 & Hy-Embodied-VLM-1.0 30B-A3B & open & \cmark & 67.7 & 49.3 & 69.8 & 56.9 & 57.8 & 82.4 & 83.7 & 91.1 & 69.8 \\
    24 & Cosmos 3 Nano, 16B~\citep{nvidia2026cosmos3} & open & \ding{55} & 71.3 & 51.8 & 65.7 & 70.4 & 47.0 & 81.8 & 73.3 & 92.7 & 69.3 \\
    25 & Gemma 4 26B-A4B & open & \cmark & \best{75.4} & 56.5 & 61.6 & 51.4 & 58.1 & 81.6 & 81.2 & 88.9 & 69.3 \\
    26 & ABot-ER-9B & open & \ding{55} & 69.0 & 46.8 & 64.9 & 69.8 & 48.0 & 81.9 & 80.3 & 92.7 & 69.2 \\
    27 & ACE-Brain-0.5-8B & open & \ding{55} & 72.3 & 54.1 & 69.2 & 66.9 & 45.5 & 78.0 & 74.7 & 90.3 & 68.9 \\
    28 & Embodied-R1.5 8B~\citep{yuan2026embodied} & open & \cmark & 72.8 & 53.3 & 72.6 & 73.9 & 41.5 & 76.8 & 72.3 & 86.3 & 68.7 \\
    29 & RoboBrain-2.5-8B & open & \ding{55} & 72.1 & 57.7 & 66.6 & 70.0 & 44.2 & 77.9 & 65.3 & 87.1 & 67.6 \\
    30 & Qwen3.5-9B (base of WoRV-0-Base-9B) & open & \cmark & 68.1 & 45.1 & 69.7 & 53.5 & 54.5 & 82.1 & 81.8 & 85.7 & 67.5 \\
    \na & Qwen3.5-9B & open & \ding{55} & 68.8 & 51.7 & 68.3 & 65.0 & 45.0 & 76.4 & 69.7 & 87.1 & 66.5 \\
    31 & Gemma 4 12B & open & \cmark & 73.1 & 52.4 & 61.6 & 50.6 & 57.1 & 79.7 & 75.9 & 87.9 & 67.3 \\
    32 & Qwen3-VL-8B & open & \ding{55} & 66.2 & 42.6 & 69.4 & 65.0 & 42.8 & 78.1 & 71.7 & 86.3 & 65.2 \\
    33 & ABot-ER-4B & open & \ding{55} & 64.3 & 40.8 & 67.4 & 64.6 & 46.2 & 79.0 & 71.3 & 81.5 & 64.4 \\
    34 & Qwen3.5-4B & open & \cmark & 66.2 & 38.6 & 60.5 & 48.2 & 51.7 & 81.6 & 81.5 & 83.1 & 63.9 \\
    35 & Qwen3-VL-4B & open & \cmark & 65.3 & 41.0 & 63.6 & 55.4 & 46.2 & 79.9 & 72.2 & 79.0 & 62.8 \\
    36 & Cosmos 3 Edge, 4B & open & \ding{55} & 65.2 & 49.6 & 49.4 & 63.8 & 39.2 & 71.0 & 64.0 & 90.3 & 61.6 \\
    37 & Isaac-0.5~\citep{perceptron2026isaac} & open & \ding{55} & 68.5 & 51.1 & 53.8 & 31.8 & 50.0 & 76.5 & 75.3 & 79.0 & 60.8 \\
    \bottomrule
  \end{tabularx}
\end{table}

\clearpage
\section{Robot Control Evaluation}
\subsection{LIBERO and LIBERO-PRO}
\label{app:pertask}
\begingroup\small
\setlength{\intextsep}{7pt}
\method solves 1{,}795/2{,}000 LIBERO and 5{,}723/8{,}000 LIBERO-PRO trials. PRO success by suite is 82.6\% on Spatial, 85.4\% on Object, 68.8\% on Goal and 49.4\% on Long.

\begin{table}[H]
  \caption{\textbf{LIBERO by suite and LIBERO-PRO by perturbation type}, success (\%). Bold marks the best scores within each family.}
  \label{tab:libero_full}
  \centering
  \tablestyle[4pt]\footnotesize\renewcommand{\arraystretch}{1.03}
  \begin{tabularx}{\textwidth}{Lrrrrr@{\hspace{14pt}}rrrrr}
    \toprule
    & \multicolumn{5}{c}{LIBERO} & \multicolumn{5}{c}{LIBERO-PRO} \\
    \cmidrule(r{14pt}){2-6}\cmidrule{7-11}
    Model & Spatial & Object & Goal & Long & Avg. & Object & Position & Language & Task & Avg. \\
    \midrule
    \modelgroup{11}{Robot control VLMs}
    PEAR & 85.6 & 97.2 & 57.4 & 53.4 & 73.4 & 60.2 & 57.5 & 73.3 & 57.4 & 62.1 \\
    PEAR-Go & 80.0 & \best{98.2} & 75.8 & 52.0 & 76.5 & 59.7 & 56.7 & 73.7 & \best{63.0} & 63.3 \\
    \ours \textbf{\method} & \best{96.4} & 89.0 & \best{90.6} & \best{83.0} & \best{89.8} & \best{70.0} & \best{67.3} & \best{87.0} & 61.9 & \best{71.5} \\
    \midrule
    \modelgroup{11}{General-purpose VLMs}
    GPT-6 Astra & \na & \na & \na & \na & 77.5 & \na & \na & \na & \na & 73.1 \\
    \midrule
    \modelgroup{11}{VLAs and WAMs}
    OpenVLA-OFT & 97.6 & 98.4 & 97.9 & 94.5 & 97.1 & 27.6 & 5.8 & 59.0 & 0.6 & 23.3 \\
    NORA & 85.6 & 87.8 & 77.0 & 45.0 & 73.9 & 70.5 & 0.0 & 86.3 & 0.0 & 39.0 \\
    MolmoAct & 87.0 & 95.4 & 87.6 & 77.2 & 86.8 & 76.0 & 1.5 & 85.8 & 1.5 & 41.0 \\
    $\pi_0$ & 96.8 & 98.8 & 95.8 & 85.2 & 94.2 & 90.5 & 0.0 & 90.5 & 0.0 & 45.3 \\
    X-VLA & 98.2 & 98.6 & 97.8 & 97.6 & 98.1 & 79.0 & 0.8 & 96.8 & 6.8 & 46.0 \\
    VLA-Adapter & 97.8 & 99.2 & 97.2 & 95.0 & 97.3 & 73.8 & 0.0 & 90.8 & 19.8 & 46.1 \\
    OpenVLA & 84.7 & 88.4 & 79.2 & 53.7 & 76.5 & \best{93.0} & 0.0 & 97.3 & 0.0 & 47.6 \\
    HABILIS Brain 0 & \best{99.4} & \best{100.0} & \best{99.4} & \best{99.4} & \best{99.6} & 71.9 & 18.1 & 93.0 & 21.5 & 51.1 \\
    RLDX-1.1 & 97.4 & 99.4 & 98.0 & 93.2 & 97.0 & 83.5 & 11.1 & 97.5 & 16.6 & 52.2 \\
    $\pi_{0.5}$ & 98.0 & 99.6 & 98.6 & 94.6 & 97.7 & 87.5 & 27.6 & 96.4 & 26.7 & 59.6 \\
    SANA-Robot-AR & \na & \na & \na & \na & \na & 89.0 & \best{47.7} & \best{98.1} & \best{37.7} & \best{68.1} \\
    \bottomrule
  \end{tabularx}
\end{table}
\paragrapht{Comparison sources.}
\citet[Table~3 and Sec.~3.3]{si2026pyruacoder} evaluate GPT-6 Astra at maximum reasoning effort with PEAR's end-effector interface on 200 LIBERO trials and 800 LIBERO-PRO trials. For LIBERO-only PEAR we use \citet{chen2026peargo} for standard LIBERO and \citet{tang2026pear} for PRO. Both PEAR-Go scores follow \citet{chen2026peargo}. HABILIS results follow \citet{pahk2026habilis}.

\paragrapht{Instruction source.}
For Language and Task perturbations, \href{https://github.com/Zxy-MLlab/LIBERO-PRO/issues/27}{filenames may retain the original instruction}. Some published results do not specify the instruction source.
For $\pi_{0.5}$~\citep{black2025pi05}, we use the \href{https://github.com/allenai/vla-evaluation-harness/blob/2a309983a49fb6f601172fbee524d9574d9d6532/docs/reproductions/openpi.md}{vla-eval reproduction}~\citep{choi2026vlaeval}. Like our evaluations of RLDX-1.1~\citep{kim2026rldx} and \method, it reads the modified instruction from the task definition. On the 2{,}000 task changes, $\pi_{0.5}$ succeeds in 26.7\% of trials with this instruction and 4.7\% with the original instruction from the filename.

\paragrapht{Published results.}
Standard LIBERO and LIBERO-PRO scores may use different checkpoints. For OpenVLA~\citep{kim2025openvla}, OpenVLA-OFT~\citep{kim2025openvlaoft}, NORA~\citep{hung2025nora}, MolmoAct~\citep{lee2026molmoact}, X-VLA~\citep{zheng2026xvla} and VLA-Adapter~\citep{wang2026vlaadapter}, we average the four published LIBERO suite scores. For $\pi_0$~\citep{black2025pi0} we use the fine-tuned results of \citet[Table~I]{kim2025openvlaoft}. PRO scores for these seven models follow \citet[Table~6]{zhao2026sanarobot}.
The \href{https://huggingface.co/Efficient-Large-Model/SANA-Robot-AR-LIBERO}{SANA-Robot-AR model card} reports 68.09\% on PRO with up to 400 steps per trial (700 on Long) and 65.36\% under the standard suite limits. It does not report standard LIBERO success.

\paragrapht{Comparison with RoMA.}
RoMA transfers to LIBERO without training on it. We compare on the 3{,}000 position and task changes reported by \citet{hu2026roma} across the three short suites (\cref{tab:speed}).
\begin{table}[H]
  \caption{\textbf{LIBERO-PRO under position and task changes.} Each suite uses 1,000 CaP-X trials~\citep{fu2026capx}. Baselines follow \citet[Table~3]{hu2026roma}.}
  \label{tab:speed}
  \centering
  \tablestyle[8pt]\footnotesize
  \renewcommand{\arraystretch}{1.24}
  \begin{tabular}{lrrrr}
    \toprule
    Model & Spatial & Object & Goal & Avg. \\
    \midrule
    Guava 4B & 25.5 & 60.0 & 38.5 & 41.3 \\
    RoMA 27B & 70.8 & 53.4 & 44.0 & 56.1 \\
    PEAR 27B & 68.1 & 82.1 & 47.5 & 65.9 \\
    \ours \textbf{\method} & \best{75.6} & \best{90.9} & \best{56.7} & \best{74.4} \\
    \bottomrule
  \end{tabular}
\end{table}
\par\endgroup

\clearpage
\subsection{RoboMME}
\label{app:robosources}

\paragrapht{Zero-shot evaluation.}
We evaluate PEAR~\citep{tang2026pear}, PEAR-Go~\citep{chen2026peargo} and SPAR~\citep{zhang2026spar} on the same 800 test episodes without subgoals. We use the PEAR checkpoint trained on LIBERO and RoboDojo. We restrict zero-shot evaluation of PEAR and PEAR-Go to RoboMME, where we validated an adapter for their native control interface.

\paragrapht{Camera conventions.}
We reflect the video, front and wrist frames horizontally to match the models' LIBERO camera conventions. At zero yaw, positive $y$ points left in the front view and right in the wrist view. Instructions, actions and the 1{,}300-step limit stay fixed.

\paragrapht{Decoding.}
For PEAR and PEAR-Go we retain prior reasoning and use $T{=}1$, top-$p{=}0.95$ and a 32,768-token limit per turn. PEAR-Go uses \texttt{xhigh} reasoning effort and a 512-image limit. Three PEAR turns reached our per-turn limit and ended without a parsed action. No PEAR-Go turn reached it. SPAR uses Think mode, $T{=}0.2$, top-$p{=}0.95$ and 512 tokens per turn.

\paragrapht{Task-level results.}
\method solves every episode on seven tasks. Two tasks account for 38 of its 55 failures (\cref{tab:robomme_tasks}). It fails on 21 of 50 ButtonUnmaskSwap trials and 17 of 50 InsertPeg trials.
\begin{table}[H]
  \caption{\textbf{\method on RoboMME test.} Success rates (\%) over 50 episodes per task.}
  \label{tab:robomme_tasks}
  \centering
  \tablestyle\small\renewcommand{\arraystretch}{1.12}
  \begin{tabularx}{\textwidth}{lLr@{\hspace{16pt}}lLr}
    \toprule
    Suite & Task & Success & Suite & Task & Success \\
    \midrule
    Counting & BinFill & 88 & Reference & PickHighlight & 94 \\
    & PickXtimes & 100 & & VideoRepick & 98 \\
    & SwingXtimes & 100 & & VideoPlaceButton & 96 \\
    & StopCube & 100 & & VideoPlaceOrder & 98 \\
    \addlinespace[5pt]
    Permanence & VideoUnmask & 100 & Imitation & MoveCube & 94 \\
    & VideoUnmaskSwap & 98 & & InsertPeg & 66 \\
    & ButtonUnmask & 100 & & PatternLock & 100 \\
    & ButtonUnmaskSwap & 58 & & RouteStick & 100 \\
    \midrule
    & & & \textbf{All tasks} & & \textbf{93.1} \\
    \bottomrule
  \end{tabularx}
\end{table}
\paragrapht{Comparison sources.}
The \href{https://robomme.github.io/leaderboard.html}{leaderboard} pools three seeds for PonderPounce-WM~\citep{jung2026ppwm}, GPS-VLA~\citep{manas2026gpsvla} and the \href{https://huggingface.co/yinchenghust/simplememvla_robomme_1600}{1$\times$ SimpleMemVLA checkpoint} (79.8\%). GPS-VLA evaluated multiple checkpoints on the test split. PonderPounce~\citep{choi2026ponderpounce} and LTM-$\pi$~\citep{sun2026ltm} report both data scales.

\clearpage
\subsection{Mind2Act World}
\label{app:mind2act}
\label{app:coverage}
\begingroup\small
\setlength{\intextsep}{7pt}
\paragrapht{Training coverage.}
The runtime supports all 30 tasks. We have input layouts for 29 tasks and successful demonstrations for 28. We have no layout for carrying a tray of loose balls (DR4) and no retained demonstration for whiteboard restoration (CP09). Every complete demonstration exceeds 384K tokens on four tasks, requiring context compaction. These are moving-rack loading (CP03), temperature-controlled cooking (CP04), returning or dodging incoming balls (CP10) and arranging coloured blocks from feedback (F2).

\paragrapht{Validation.}
\label{app:mindprotocol}
We evaluate all 900 public Clean validation layouts, counting the first valid result per layout across runs with identical settings. Two slow CP04 episodes (one easy, one medium) were cancelled before the wall-time limit and scored as zero. Including or excluding them gives 33.8 overall to one decimal place. Binary success is 37.6\%. For WAX we use the partial-credit score of 16.81 from \citet[Table~4]{sun2026wax}.

\paragrapht{Development subset.}
The development set is a subset of the validation split. For each task and difficulty level, we sort the ten layouts by the SHA-1 hash of their names and take the first three. This selects 270 layouts ($30$ tasks $\times$ $3$ levels $\times$ $3$ layouts). \method scores 33.3 on this subset.

\paragrapht{Test scores.}
Mind and Act each contribute 25\% to the overall score and the combined Mind2Act suite contributes 50\%. We rank the \href{https://mind2act-world.com/leaderboard.html}{official Clean test results} within each track before rounding. The agent and end-to-end tracks correspond to general-purpose VLMs and to VLAs and WAMs, respectively. We report our validation results separately in \cref{tab:mind2act}.
\begin{table}[H]
  \caption{\textbf{Mind2Act World, Clean test.} M2A denotes the combined Mind2Act suite. Rankings are from 27 December 2026.}
  \label{tab:mind2act_full}
  \centering
  \tablestyle[8pt]\small
  \begin{tabularx}{0.9\textwidth}{rLrrrr}
    \toprule
    Rank & Model & Mind & Act & M2A & \textbf{Overall} \\
    \midrule
    \modelgroup{6}{General-purpose VLMs}
    1 & GPT-6 Astra & \best{55.9} & \best{44.6} & \best{13.3} & \best{31.8} \\
    2 & DeepSeek V4.1 Flash & 11.0 & 11.8 & 0.2 & 5.8 \\
    3 & Gemini 4 Argon & 5.7 & 13.2 & 0.1 & 4.8 \\
    \midrule
    \modelgroup{6}{VLAs and WAMs}
    1 & HWM-0~\citep{wang2026hwm} & \best{17.8} & \best{39.9} & \best{15.3} & \best{22.1} \\
    2 & DM0.5~\citep{dexmal2026dm05} & 13.0 & 28.2 & 5.2 & 12.9 \\
    3 & InternW0-$\Delta$ & 6.0 & 20.9 & 4.9 & 9.2 \\
    4 & Xiaomi-Robotics-1 & 4.7 & 25.0 & 3.4 & 9.1 \\
    5 & KinRT & 7.9 & 17.8 & 5.3 & 9.1 \\
    6 & $\pi_{0.5}$ & 6.6 & 16.7 & 6.2 & 8.9 \\
    7 & OpenWAM & 4.5 & 22.4 & 4.0 & 8.7 \\
    8 & Liber-0 Lite & 2.9 & 20.6 & 2.6 & 7.2 \\
    9 & StarVLA & 2.2 & 19.9 & 3.0 & 7.0 \\
    10 & X-VLA & 2.1 & 23.2 & 0.9 & 6.8 \\
    11 & G0.5 & 3.7 & 16.7 & 3.2 & 6.7 \\
    12 & LingBot-VLA & 8.2 & 10.4 & 3.3 & 6.3 \\
    13 & Awomo-0.5 & 1.6 & 17.6 & 1.1 & 5.4 \\
    14 & FastWAM & 2.0 & 13.3 & 1.3 & 4.5 \\
    15 & GigaWorld-Policy & 2.1 & 11.6 & 0.4 & 3.6 \\
    16 & X-WAM & 2.1 & 7.9 & 0.1 & 2.5 \\
    17 & GR00T-N1.7 & 0.5 & 8.4 & 0.3 & 2.4 \\
    \bottomrule
  \end{tabularx}
\end{table}
\par\endgroup

\end{document}